\documentclass[preprint,11pt]{elsarticle}
\usepackage[toc,page]{appendix}

\usepackage{amsmath,amsthm,amsfonts,amssymb,mathtools,mathrsfs,bm}
\usepackage{hyperref}
\usepackage{dsfont}
\usepackage{multirow}
\usepackage{tikz}
\usetikzlibrary{patterns}
\usepackage{subcaption}
\usepackage{pgfplots}
\pgfplotsset{compat=newest}
\usepackage{float,indentfirst,algorithm}
\usepackage{booktabs}
\usepackage{multicol}
\usepackage{nomencl}
\usepackage[normalem]{ulem}
\usepackage{mathrsfs}
\usepackage[margin=1in]{geometry}
\usepackage[capitalise]{cleveref}
\usepackage{ulem}
\makenomenclature
\usepackage{etoolbox}
\renewcommand\nomgroup[1]{%
  \item[\bfseries
  \ifstrequal{#1}{A}{Symbols}{%
  \ifstrequal{#1}{B}{Operators}{}}%
]}

\theoremstyle{plain}

\newtheorem{theorem}{Theorem}

\newtheorem{definition}{Definition}
\newtheorem{lemma}{Lemma}
\newtheorem{proposition}{Proposition}

\makeatletter
\def\ps@pprintTitle{%
   \let\@oddhead\@empty
   \let\@evenhead\@empty
   \def\@oddfoot{\reset@font\hfil\thepage\hfil}
   \let\@evenfoot\@oddfoot
}
\makeatother

\definecolor{darkred}{rgb}{.7,0,0}
\definecolor{darkblue}{rgb}{0,0,.7}
\definecolor{darkgreen}{rgb}{0,.7,0}

\hypersetup{
pdfauthor={Weijun Zhang, Chenyu Zeng, Jitong Zhu, Daniel Zhengyu Huang, Pengzhan Jin}
}

\begin{document}

\begin{frontmatter}
  \title{SympNO: Intrinsic structure-preserving symplectic neural operator for Hamiltonian PDEs}
  \author[a]{Weijun Zhang\fnref{fn1}}
  \author[a]{Chenyu Zeng\fnref{fn1}}
  \author[a]{Jitong Zhu}
  \author[b,c]{Daniel Zhengyu Huang\corref{cor1}}
  \author[d]{Pengzhan Jin\corref{cor1}}
  
  \address[a]{School of Mathematical Sciences, Peking University, Beijing 100871, China}
  \address[b]{Beijing International Center for Mathematical Research, Peking University, Beijing 100871, China}
  \address[c]{Center for Machine Learning Research, Peking University, Beijing 100871, China}
  \address[d]{National Engineering Laboratory for Big Data Analysis and Applications, Peking University, Beijing 100871, China}

  \fntext[fn1]{These authors contributed equally to this work.}

  \cortext[cor1]{Corresponding authors. Emails: huangdz@bicmr.pku.edu.cn (D. Z. Huang), jpz@pku.edu.cn (P. Jin)}

  \begin{abstract}
    We propose an intrinsically structure-preserving symplectic neural operator for learning the flow maps of Hamiltonian PDEs. 
    Conventional symplectic neural networks, such as G-SympNet, preserve symplecticity by composing maps that alternately update either the coordinate or the momentum variable using the gradient of a scalar potential. Originally designed for finite-dimensional Hamiltonian ODEs, G-SympNet performs poorly in our experiments when applied to spatial discretizations of Hamiltonian PDEs.
    To accommodate mappings between infinite-dimensional function spaces, we extend the G-SympNet construction into an operator setting by replacing the finite-dimensional gradient module in each symplectic shear map with an FNO-style functional gradient module, and refer to the resulting symplecticity-preserving neural operator architecture as SympNO.
    We further prove that SympNO can approximate the fixed-time flow maps of autonomous Hamiltonian PDEs to arbitrary accuracy under certain assumptions. The numerical experiments on Hamiltonian PDEs, including the wave equation, the Klein--Gordon equation, and the Schr\"odinger equation, show that SympNO outperforms G-SympNet, FNO, and another recent symplectic neural operator (SNO) in terms of both one-step and long-time prediction accuracy.
  \end{abstract}

\end{frontmatter}


\section{Introduction}

Many physical phenomena, including wave propagation, quantum dynamics, and nonlinear field interactions, are governed by time-dependent partial differential equations. Because the state of such a system is a spatially distributed field rather than a finite-dimensional vector, its evolution over a prescribed time interval is naturally represented by a flow operator acting between function spaces. Learning such operators from data serves two complementary purposes. When the governing equations are known but expensive to solve, a learned flow operator provides an efficient surrogate for repeated simulations~\cite{benner2015survey,de2022cost,azizzadenesheli2024neural,huang2026cost}. When the governing laws, constitutive relations, or physical parameters are unknown or only partially known, learning the flow operator directly from paired snapshots provides a nonparametric, data-driven model of the underlying dynamics~\cite{zhu2026identifiable,chen2022deep,wang2017physics,parolini2025structure,bhattacharya2025learning,boulle2022data}.

Neural operators have emerged as a natural framework for learning such function-to-function mappings directly from data~\cite{zhu2018bayesian,khoo2019switchnet,kovachki2023neuraloperator,lu2021learning,lu2021deepxde}. Rather than parameterizing mappings between fixed-dimensional vectors, neural operators are designed to approximate nonlinear operators acting on functions and can be evaluated on compatible spatial discretizations. 
In practice, many neural operator architectures connect
infinite-dimensional function spaces with finite-dimensional computation through prescribed or learned basis representations. For example, the Fourier neural operator (FNO)~\cite{nelsen2021random,li2021fno,kovachki2023neuraloperator} and its variants~\cite{lingsch2023beyond,li2023fourier,zeng2025point,han2026geometric}  apply learned transformations to truncated Fourier coefficients within each operator layer. Other prescribed basis representations include
multiwavelets~\cite{gupta2021multiwavelet}, Legendre polynomial bases
~\cite{hu2025manifold,xu2026meno}, and Laplace--Beltrami eigenbases
~\cite{bonev2023spherical,chen2024learning}. DeepONet~\cite{lu2021learning} and its multi-input extension~\cite{jin2022mionet} represent the output using learned basis functions, and PCA- and POD-based networks~\cite{hesthaven2018non,bhattacharya2021model,cheng2026podno} encode and reconstruct functions using
data-driven bases.
From this perspective, basis functions provide the bridge between continuous fields and finite-dimensional neural computation.

For evolutionary PDEs, a neural operator is commonly trained to approximate a fixed-step flow operator \(\Psi^\tau\) and is then applied repeatedly to generate long-term predictions. This autoregressive setting differs fundamentally from learning a static input-output operator: even small one-step errors may accumulate under repeated composition, leading to inaccurate or unstable long-time dynamics. Consequently, accurate one-step approximation alone may be insufficient, and incorporating the intrinsic structure of the underlying dynamics becomes particularly important.
This consideration is especially relevant for Hamiltonian PDEs, whose exact flow operators preserve an underlying symplectic structure~\cite{feng2010symplectic,hairer2006geometric}.

Geometric structure has also motivated a broad class of structure-preserving
neural architectures. Hamiltonian neural networks ~\cite{greydanus2019hamiltonian} parameterize the Hamiltonian function and recover the vector field through Hamilton’s equations, while the models in \cite{zhong2020symplectic} and \cite{finzi2020simplifying} provide more detailed parameterizations of the Hamiltonian function in the contexts of control and constraints, respectively. There are also Deep Lagrangian Networks \cite{lutter2019deep} and Lagrangian Neural Networks \cite{cranmer2020lagrangian}, which derive dynamics from learned Lagrangians. In addition to Hamiltonian and Lagrangian structures, further examples include volume-preserving structure \cite{dinh2014nice,zhu2022approximation,zhu2022vpnets}, symplectic structure \cite{chen2020symplectic,jin2020sympnets,horn2022structure,chen2026reduced,canizares2026symplectic}, Poisson structure \cite{jin2023poisson,eldred2024lie}, contact structure \cite{testa2025geometric,huang2026herglotz}, and dissipative structure \cite{zhong2020dissipative,hernandez2021structure,desai2021port,chang2026unsupervised}, among others. Specifically, for Hamiltonian dynamical systems, given that parameterizing the Hamiltonian is not equivalent to preserving the symplectic structure, previous studies \cite{chen2020symplectic,zhu2022numerical} point out that applying a symplectic integrator in Hamiltonian system learning ensures that the predicted flow map preserves the symplectic structure and yields improved backward error analysis results. Nevertheless, predicting the flow of neural ODEs via numerical integrators is extremely slow and computationally expensive. To overcome this obstacle, explicit symplecticity-preserving architectures have been proposed to learn the  flow maps of Hamiltonian systems directly, including the representative SympNets \cite{jin2020sympnets}, H\'enon-map networks \cite{burby2021fast}, and generating-function networks \cite{chen2021datadriven}. Most of these methods, however, operate on
fixed finite-dimensional phase spaces, so applying them to spatially discretized PDEs
produces models tied to a particular grid rather than operators acting directly
on functions. Recent work has therefore begun to incorporate geometric
structure into function-space learning: neural differential operators impose
Hamiltonian constraints in structural dynamics~\cite{najera2023structure},
Hamiltonian neural PDE solvers learn scalar functionals and obtain their
functional derivatives by automatic differentiation
~\cite{zhou2026hamiltonian}, energy-projection FNOs enforce prescribed
invariants~\cite{obieke2026structure}, and SNO parameterizes symplectic flow
operators using self-adjoint Fourier neural operator modules
~\cite{makara2026symplectic}. The present work advances this direction by developing approximation theory
for symplecticity-preserving neural operators, covering both variational gradient
modules and Hamiltonian flow maps.

\paragraph{Contributions}
The main contributions of this work are as follows.
\begin{itemize}
    \item We formulate an intrinsically symplectic neural operator (SympNO), whose
    functional gradient modules combine an FNO-style analysis map with its
    exact Hilbert adjoint. 

    \item Under certain assumptions, we prove that
the functional gradient modules uniformly approximate continuous variational
gradients on compact sets, and further show that finite-depth SympNOs uniformly
approximate, on compact sets, the fixed-time flow maps of sufficiently smooth,
globally defined autonomous Hamiltonian flows.

    \item We evaluate SympNO on four periodic Hamiltonian PDE benchmarks: the
    one-dimensional linear wave, linear Schr\"odinger, and nonlinear
    Klein--Gordon equations, and a two-dimensional nonlinear wave equation.
    Against G-SympNet, SNO, FNO, and a residual FNO, SympNO gives the smallest
    terminal relative state error in all four reported long-horizon rollouts
    and the smallest maximum relative Hamiltonian deviation in all
    four cases.
\end{itemize}

The remainder of the paper is organized as follows.
\Cref{sec:preliminaries} introduces Hamiltonian flows, symplectic maps, and
functional gradient shears on a Hilbert space. \Cref{sec:sympno} presents the
SympNO architecture and its implementation. \Cref{sec:approximation_results}
establishes the approximation results for variational gradients and
Hamiltonian flow maps. \Cref{sec:numerical_experiments} reports the numerical
experiments, followed by concluding remarks. The appendices collect additional
notation, proofs, implementation details, and supplementary experiments.

\section{Preliminaries}
\label{sec:preliminaries}

We first introduce symplectic structures on a Hilbert phase space and recall the structure-preserving properties of Hamiltonian flows. We then explain how self-adjoint Hessians give rise to symplectic gradient shear maps, which form the building blocks of SympNO.

\subsection{Symplectic structures and Hamiltonian flows}
\label{sec:symplectic_structure}

Let $\mathcal X$ be a real Hilbert space with inner product
$\langle\cdot,\cdot\rangle_{\mathcal X}$, and equip the phase space
\begin{equation}
    \mathcal M:=\mathcal X\times\mathcal X
\end{equation}
with the product inner product. Introduce the canonical skew-adjoint operator
\begin{equation}
    J
    =
    \begin{pmatrix}
        0 & I\\
        -I & 0
    \end{pmatrix},
    \qquad
    J^*=-J,
    \qquad
    J^{-1}=-J,
    \label{eq:canonical_J}
\end{equation}
where $I$ is the identity on $\mathcal X$ and ${}^*$ denotes the Hilbert adjoint. For a differentiable scalar functional $\mathcal E$ on a Hilbert space, let $\nabla\mathcal E$ denote its Riesz-represented gradient, characterized by
$D\mathcal E(u)[h]=\langle\nabla\mathcal E(u),h\rangle$, where $D$ denotes the Fr\'echet derivative.

The canonical symplectic form on $\mathcal M$ is
\begin{equation}
    \omega(\xi,\eta)
    = \langle \xi,J\eta\rangle_{\mathcal M},
    \qquad \xi,\eta\in\mathcal M.
\end{equation}
A differentiable map is symplectic if its linearization preserves this form.

\begin{definition}[Symplectic map]
\label{def:symplectic_map}
Let $\Psi:\mathcal M\to\mathcal M$ be a $C^1$ map. We call $\Psi$ symplectic if
\begin{equation}
    D\Psi(z)^* J D\Psi(z)
    =
    J,
    \qquad
    \forall z\in\mathcal M.
    \label{eq:symplectic_operator_condition}
\end{equation}
\end{definition}

\noindent In finite dimensions, the Hilbert adjoint reduces to the matrix transpose, and~\eqref{eq:symplectic_operator_condition} becomes the familiar condition
\begin{equation}
    D\Psi(z)^T J D\Psi(z)=J.
\end{equation}

\noindent A useful property of symplectic maps is closure under composition.

\begin{proposition}[Composition of symplectic maps]
\label{prop:symplectic_composition}
If $\Psi_1$ and $\Psi_2$ are symplectic maps, then
$\Psi_2\circ\Psi_1$ is also symplectic.
\end{proposition}

We now introduce Hamiltonian dynamics on this phase space.

\begin{definition}[Hamiltonian system]
\label{def:hamiltonian_system}

Let $\mathcal H:\mathcal M\to\mathbb R$ be a continuously Fr\'echet
differentiable Hamiltonian functional. The Hamiltonian system is defined by
\begin{equation}
    \dot{z}
    =
    J\nabla\mathcal H(z),\quad z\in\mathcal{M}.
    \label{eq:hamiltonian_system}
\end{equation}
In canonical coordinates $z=(q,p)\in\mathcal{M}$, this system becomes
\begin{equation}
    \dot{q}
    =
    \nabla_p\mathcal{H}(q,p),
    \qquad
    \dot{p}=-
    \nabla_q\mathcal{H}(q,p).
\end{equation}
Here $q$ and $p$ usually denote the generalized
coordinate and conjugate momentum, respectively.
\end{definition}

\noindent Let $\Psi^t:z(0)\mapsto z(t)$ denote the flow map of
\eqref{eq:hamiltonian_system}. The exact Hamiltonian flow satisfies the following structure-preserving properties.

\begin{proposition}[Structure preservation of Hamiltonian flows]
\label{prop:hamiltonian_flow}
Let $\mathcal H\in C^2(\mathcal M;\mathbb R)$, and suppose that
the Hamiltonian system \eqref{eq:hamiltonian_system} generates a flow $\Psi^t:\mathcal{M}\to\mathcal{M}$ that is $C^1$ with
respect to the initial data. Then, for every $z\in\mathcal M$ and every
$t$ for which the flow is defined,
\begin{equation}
    D\Psi^{t}(z)^* J D\Psi^{t}(z)
    =
    J,\qquad \mathcal H
    \left(
        \Psi^{t}(z)
    \right)
    =
    \mathcal H(z).
\end{equation}
\end{proposition}
\noindent Hence the exact flow is symplectic and preserves the Hamiltonian. When learning Hamiltonian flow maps, we therefore seek models that preserve the symplectic structure by construction. The symplectic shear maps below serve as an effective construction tool.

\subsection{Self-adjoint operators and symplectic shear maps}
\label{sec:prelim_gradient}

A shear updates one canonical field while leaving the other unchanged.
For a $C^1$ map $g:\mathcal X\to\mathcal X$, the update $(q,p)\mapsto(q+g(p),p)$ is symplectic if and only if $Dg(p)$ is self-adjoint at every $p$.
Choosing $g$ as the gradient of a $C^2$ scalar functional enforces this condition.

For $\mathcal E\in C^2(\mathcal X;\mathbb R)$, the Hessian
$\nabla^2\mathcal E(u):=D(\nabla\mathcal E)(u)$ is self-adjoint for every
$u\in\mathcal X$.

\begin{proposition}[Symplectic shear maps]
\label{prop:symplectic_shear}
Let
$\mathcal E\in C^2(\mathcal X;\mathbb R)$, and define
\begin{align}
    \mathcal S_{\mathcal E}^{q}(q,p)
    &=
    \left(
        q+\nabla\mathcal E(p),
        p
    \right),
    \label{eq:upper_shear}
    \\
    \mathcal S_{\mathcal E}^{p}(q,p)
    &=
    \left(
        q,
        p+\nabla\mathcal E(q)
    \right).
    \label{eq:lower_shear}
\end{align}
Then both
$\mathcal S_{\mathcal E}^{q}$
and
$\mathcal S_{\mathcal E}^{p}$
are symplectic.
\end{proposition}
\begin{proof}
The derivative of the upper shear has the block form
\begin{equation}
    D\mathcal S_{\mathcal E}^{q}(q,p)
    =
    \begin{pmatrix}
        I & \nabla^2\mathcal E(p)\\
        0 & I
    \end{pmatrix}.
\end{equation}
A direct block calculation using the self-adjointness of $\nabla^2\mathcal E(p)$ gives $D\mathcal S_{\mathcal E}^{q}(q,p)^*JD\mathcal S_{\mathcal E}^{q}(q,p)=J$. The proof for $\mathcal S_{\mathcal E}^{p}$ is analogous.
\end{proof}

Combining \cref{prop:symplectic_composition,prop:symplectic_shear}, any
finite composition of gradient shear maps remains symplectic.
This observation is the basic structural principle behind both
G-SympNet~\cite{jin2020sympnets} and the proposed SympNO.

\section{Symplectic neural operator}
\label{sec:sympno}

\begin{figure}[!htbp]
\centering
\begin{tikzpicture}
    \node[anchor=south west,inner sep=0] (architecture) at (0,0)
        {\includegraphics[width=\linewidth]{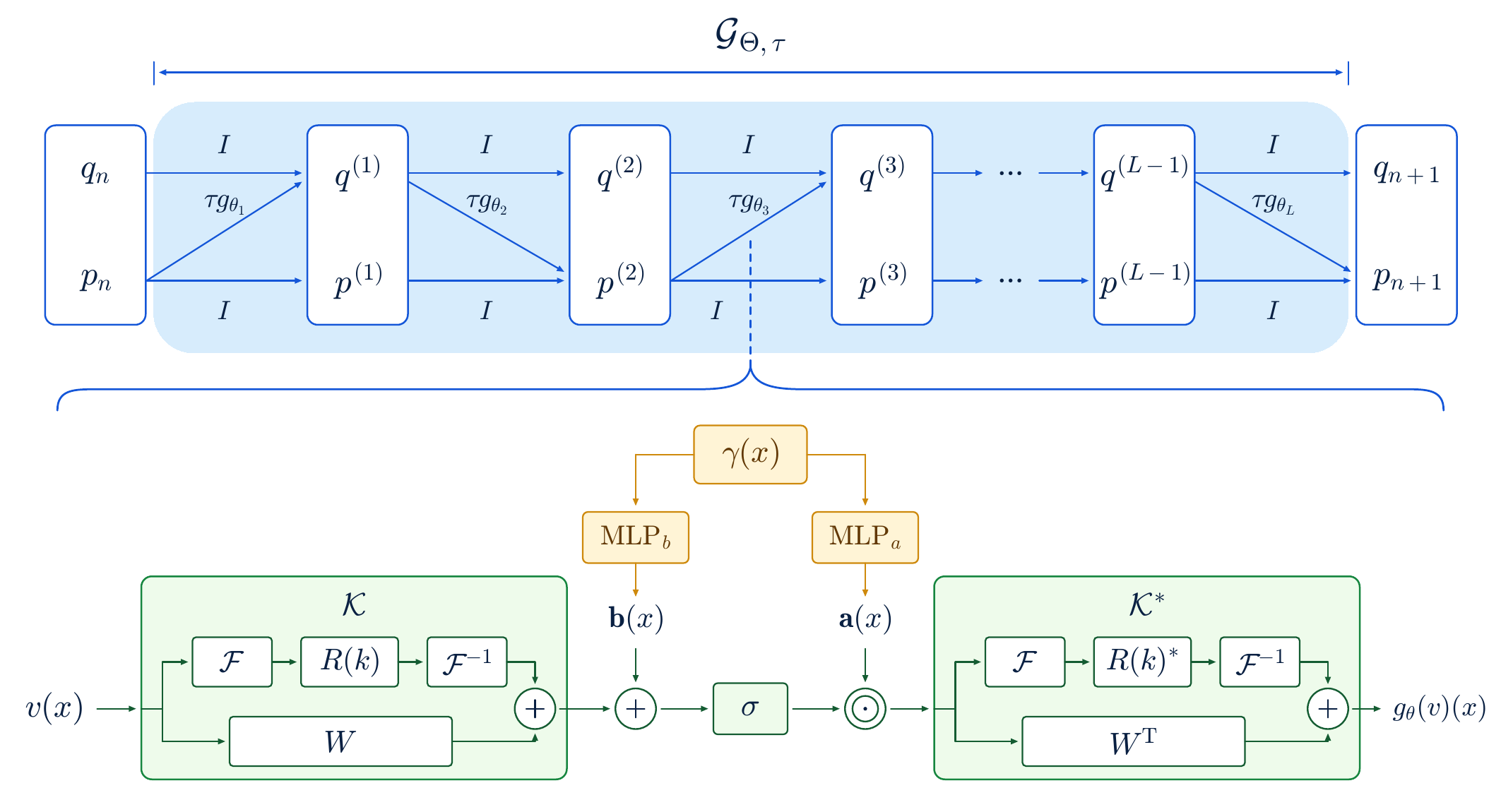}};
    \begin{scope}[x={(architecture.south east)},y={(architecture.north west)}]
        \node[anchor=north west,font=\small\bfseries,text=black]
            at (0.015,0.995) {(a) SympNO time-stepping map};
        \node[anchor=north west,font=\small\bfseries,text=black]
            at (0.015,0.46) {(b) Functional gradient module};
    \end{scope}
\end{tikzpicture}
\caption{SympNO architecture.
(a) A learned time-stepping map $\mathcal G_{\Theta,\tau}$ alternates
updates of $q$ and $p$ through functional gradient modules.
(b) Each module has the form
$\mathfrak g_\theta(v)=\mathcal K^*[\mathbf a\odot\sigma(\mathcal Kv+\mathbf b)]$.
}
\label{fig:sympno_architecture}
\end{figure}

We construct SympNO by composing the gradient shear maps introduced in~\cref{sec:prelim_gradient}, with their functional gradients represented by trainable operator modules.
For Hamiltonian PDEs, the state $z(t)=(q(t),p(t))$ consists of spatially distributed fields. Given pairs of states separated by a fixed time step $\tau>0$, we seek to approximate the flow map
\begin{equation}
    z_{n+1}=\Psi^\tau(z_n),
    \qquad z_n=z(n\tau).
    \label{eq:flow_learning_target}
\end{equation}
The learned operator is then applied repeatedly to predict the solution trajectory.
We first construct functional gradient modules, then specify their Fourier and spatial parameterization, and finally assemble the SympNO architecture shown in~\cref{fig:sympno_architecture}.

\subsection{Functional gradient modules}
\label{sec:functional_gradient_modules}

To parameterize the gradients in the shear maps, we extend the finite-dimensional gradient module of G-SympNet to functions.

\textbf{G-SympNet gradient module.}
For a finite-dimensional input $v\in\mathbb R^n$, the gradient module of G-SympNet~\cite{jin2020sympnets} maps $\mathbb R^n$ to itself, has internal width $d_g$, and takes the form
\begin{equation}
    g_\theta: \mathbb R^n \to \mathbb R^n,\qquad g_\theta(v)
    =
    K^{T}
    \left[
        a\odot
        \sigma(K v+b)
    \right].
    \label{eq:gsympnet_gradient_module}
\end{equation}
Here, $K\in\mathbb R^{d_g\times n}$ and $a,b\in\mathbb R^{d_g}$ are the learnable parameters of the module, $\sigma\in C^1(\mathbb R)$ is the activation function, and $\odot$ denotes the Hadamard product. The transpose in~\eqref{eq:gsympnet_gradient_module} is essential: it makes $g_\theta$ the gradient of the scalar potential
\begin{equation}
    g_\theta(v)=\nabla E_\theta(v),\qquad
    E_\theta(v):=\sum_{j=1}^{d_g}a_j\phi((Kv)_j+b_j),
    \qquad \phi'=\sigma.
\end{equation}
Alternating between the corresponding upper and lower triangular shear maps then yields G-SympNet.

\textbf{SympNO functional gradient module.} To construct a function-to-function model, SympNO extends~\eqref{eq:gsympnet_gradient_module} to the periodic scalar-field space $\mathcal X:=L^2(\mathbb T^d;\mathbb R)$, where $\mathbb T^d=(\mathbb R/\mathbb Z)^d$.
The matrix and its transpose are replaced by a bounded linear operator and its Hilbert adjoint. Let
\begin{equation}
    \mathcal K:
    \mathcal X\to\mathcal Y,  \qquad \mathcal Y := L^2(\mathbb T^d;\mathbb R^{d_g}),
\end{equation}
be a bounded, parameterized linear analysis operator, and denote its Hilbert adjoint by $\mathcal K^*$. The corresponding functional gradient module is
\begin{equation}\label{eq:sympno_gradient_operator}
    \boxed{\mathfrak{g}_\theta:\mathcal X \to \mathcal X, \qquad \mathfrak{g}_\theta(v)(x)
    =
    \mathcal K^*
    \left[
        \mathbf{a}\odot
        \sigma
        \bigl(\mathcal K v+\mathbf{b} \bigr)
    \right](x).}
\end{equation}
Here, $\mathbf{a},\mathbf{b}\in C(\mathbb T^d;\mathbb R^{d_g})$ are parameterized
coefficient fields dependent on spatial position, and $\sigma\in C^1(\mathbb R)$ is an activation function. The learnable parameters of the module are those defining
$\mathbf{a}$, $\mathbf{b}$, and $\mathcal K$. Both $\sigma$ and the Hadamard product in
\eqref{eq:sympno_gradient_operator} are applied pointwise in space and
componentwise across channels.

To verify that $\mathfrak g_\theta$ is a functional gradient, define
\begin{equation}
    \mathcal E_\theta(v)
    :=
    \int_{\mathbb T^d}
    \sum_{j=1}^{d_g}
    a_{j}(x)\,
    \phi\!\bigl(
        (\mathcal{K} v)_j(x)+b_{j}(x)
    \bigr)
    \,dx.
    \label{eq:sympno_potential_functional}
\end{equation}
Here $\mathbf a=(a_1,\ldots,a_{d_g})$,
$\mathbf b=(b_1,\ldots,b_{d_g})$, and $\phi'=\sigma$. For $v,h\in\mathcal X$, differentiation and the defining property of the Hilbert adjoint give
\begin{equation}\label{eq:sympno_potential_derivative}
     D\mathcal E_\theta(v)[h]=
    \left\langle
        \mathbf a\odot\sigma(\mathcal K v+\mathbf b),\mathcal K h
    \right\rangle_{\mathcal Y}=
    \left\langle
        \mathcal K^*\left[\mathbf a\odot\sigma(\mathcal K v+\mathbf b)\right],h
    \right\rangle_{\mathcal X}
    =\langle\mathfrak g_\theta(v),h\rangle_{\mathcal X}.
\end{equation}
If $\mathcal E_\theta\in C^2(\mathcal X;\mathbb R)$, the corresponding
shear maps are symplectic by \cref{prop:symplectic_shear}.

\subsection{Analysis operator and spatial coefficient fields}
\label{sec:sympno_parameterization}

\textbf{Analysis operator and its adjoint.} Following the Fourier parameterization in FNO~\cite{li2021fno}, we define the analysis operator as
\begin{equation}
(\mathcal K u)(x)
    =
    (\mathcal F^{-1}\mathcal R\mathcal F u)(x)
    +
    Wu(x).
\label{eq:sympno_analysis_operator}
\end{equation}
Here $\mathcal F$ and $\mathcal F^{-1}$ denote the Fourier transform and its inverse.
Let $k_{\max}$ be the Fourier cutoff and write $\widehat u=\mathcal Fu$.
The operator $\mathcal R$ acts modewise as
\begin{equation}
    (\mathcal R\widehat u)(k)
    =
    R(k)\widehat u(k),
    \qquad
    R(k)\in\mathbb C^{d_g\times 1},
    \qquad
    R(k)=0
    \quad\text{for }\lVert k \rVert _\infty > k_{\max},
    \label{eq:sympno_fourier_local_components}
\end{equation}
and $W\in\mathbb R^{d_g\times 1}$ acts pointwise on $u$. We impose $R(-k)=\overline{R(k)}$ so that the Fourier branch maps real-valued inputs to real-valued fields.

With the channel-summed $L^2$ inner product on $\mathcal Y$, the adjoint
acts on $w\in\mathcal Y$, with $\widehat w=\mathcal Fw$, as
\begin{equation}\label{eq:sympno_analysis_adjoint}
    (\mathcal K^*w)(x)
    =
    (\mathcal F^{-1}\mathcal R^*\mathcal F w)(x)
    +
    W^{T}w(x),
    \qquad
    (\mathcal R^*\widehat w)(k)
    =
    R(k)^*\widehat w(k),
\end{equation}
where $R(k)^*$ denotes the conjugate transpose. Thus, the synthesis path uses the adjoints of the
same Fourier multipliers and local weights in the analysis path instead of an independently parameterized decoder.

\textbf{Spatial coefficient fields.} The field $\mathbf{a}$ modulates the contribution of each hidden channel,
whereas $\mathbf{b}$ provides a position-dependent shift before the activation function is applied. In our implementation, the coefficient fields $\mathbf a$ and $\mathbf b$
are parameterized by multilayer perceptrons (MLPs) with periodic
coordinate features:
\begin{equation}
    \mathbf{a}(x)
    =
    \operatorname{MLP}_{a}(\gamma(x)),
    \qquad
    \mathbf{b}(x)
    =
    \operatorname{MLP}_{b}(\gamma(x)),
    \label{eq:sympno_position_fields}
\end{equation}
where $\gamma:\mathbb T^d\to\mathbb R^{2ld}$ concatenates the features
\begin{equation}\label{eq:sympno_periodic_features}
    \sin(2\pi i x_j),\quad
    \cos(2\pi i x_j),\quad
    \qquad
    i=1,\ldots,l,\quad j=1,\ldots,d,
\end{equation}
Here $l$ is a hyperparameter, set to $2$ in the experiments. This parameterization produces continuous, periodic, position-dependent
coefficients without assigning an independent parameter to every grid
point.

\subsection{Overall architecture of SympNO}
\label{sec:sympno_architecture}

We incorporate the operator module~\eqref{eq:sympno_gradient_operator}
into the triangular update pattern used by the finite-dimensional
G-SympNet. For the fixed sampling interval $\tau>0$ in~\eqref{eq:flow_learning_target}, define
\begin{align}
    \mathcal B_{\theta,\tau}^{q}(q,p)
    &=
    \bigl(q+\tau\mathfrak{g}_\theta(p),p\bigr),
    \label{eq:sympno_q_shear}
    \\
    \mathcal B_{\theta,\tau}^{p}(q,p)
    &=
    \bigl(q,p+\tau\mathfrak{g}_\theta(q)\bigr).
    \label{eq:sympno_p_shear}
\end{align}
If $\mathcal E_\theta\in C^2(\mathcal X;\mathbb R)$, then
$\tau\mathfrak g_\theta=\nabla(\tau\mathcal E_\theta)$, and
\cref{prop:symplectic_shear} implies that both layers are symplectic.

A depth-$L$ SympNO is obtained by alternating these two types of layers:
\begin{equation}
    \mathcal G_{\Theta,\tau}
    =
    \mathcal B_{\theta_L,\tau}
    \circ\cdots\circ
    \mathcal B_{\theta_1,\tau},
    \qquad
    \Theta=(\theta_1,\ldots,\theta_L),
    \label{eq:sympno_composition}
\end{equation}
where the layers $\mathcal B_{\theta_{\ell},\tau}$ alternate between
$\mathcal B_{\theta_{\ell},\tau}^{q}$ and
$\mathcal B_{\theta_{\ell},\tau}^{p}$ and have independent trainable parameters. We train $\mathcal G_{\Theta,\tau}$ to approximate the one-step flow $\Psi^\tau$. By \cref{prop:symplectic_composition},
$\mathcal G_{\Theta,\tau}$ is symplectic whenever
$\mathcal E_{\theta_{\ell}}\in C^2(\mathcal X;\mathbb R)$ for
$\ell=1,\ldots,L$.

Thus far, we have presented the complete architecture of SympNO and demonstrated that it is indeed symplectic. In the next section, we will further show several approximation results for SympNO.

\section{Approximation results}
\label{sec:approximation_results}

A noteworthy point is that the position-independent periodic Fourier parameterization of SNO~\cite[Sections 4.2--4.3]{makara2026symplectic}, with spatially shared pointwise networks, is translation equivariant.
In particular, at the zero input, its gradient modules produce only spatially constant outputs.
They therefore cannot approximate arbitrary variational gradients uniformly on compact sets containing zero, as illustrated by
\begin{equation}
    \mathcal E_c(u)=\int_{\mathbb T^d}c(x)u(x)\,dx,
    \qquad \nabla\mathcal E_c(u)=c,
    \qquad c\in\mathcal X\ \text{nonconstant}.
\end{equation}
This indicates that SNO lacks the approximation capability for flow maps of non-translation-equivariant Hamiltonian PDEs. In contrast, SympNO allows spatially varying coefficient fields $\mathbf a(x)$ and $\mathbf b(x)$, removing this restriction while retaining the variational structure. In fact, the constructed functional gradient modules are able to approximate continuous variational gradients uniformly on compact sets, thereby leading to the overall approximation property of SympNO.

Specifically, we establish two approximation results: functional gradient modules
approximate variational gradients, and SympNO approximates Hamiltonian
flow maps by composing the associated symplectic shear layers.
We work on $\mathcal X=L^2(\mathbb T^d;\mathbb R)$ and
$\mathcal M=\mathcal X\times\mathcal X$.

\begin{theorem}[Approximation properties of SympNO functional gradient modules]
\label{thm:gradient_operator_uat}
Let $\mathcal E\in C^1(\mathcal X;\mathbb R)$ have a continuous Hilbert
gradient $\nabla\mathcal E:\mathcal X\to\mathcal X$. For every compact set $K\subset\mathcal X$ and every $\varepsilon>0$, there exists a SympNO functional gradient module with the exact GELU activation, finite width, a finite Fourier cutoff, and $W=0$ such that
\begin{equation}
    \sup_{u\in K}
    \|\mathfrak g_\theta(u)-\nabla\mathcal E(u)\|_{\mathcal X}
    <\varepsilon.
    \label{eq:gradient_module_uat}
\end{equation}
Moreover, $\mathfrak g_\theta\in C^1(\mathcal X;\mathcal X)$, and its
Fr\'echet derivative is self-adjoint at every $u\in\mathcal X$:
$D\mathfrak g_\theta(u)
    =
    D\mathfrak g_\theta(u)^*$.
\end{theorem}

The next result concerns the complete SympNO architecture at a fixed
time step.

\begin{theorem}[Approximation properties of SympNO for autonomous Hamiltonian flows]
\label{thm:hamiltonian_flow_approximation}
Let $\mathcal H\in C^3(\mathcal M;\mathbb R)$ be an autonomous
Hamiltonian whose system~\eqref{eq:hamiltonian_system} generates a
global flow $\Psi^t:\mathcal M\to\mathcal M$ for $t\in\mathbb R$.
For every fixed $\tau>0$, every compact set $K\subset\mathcal M$,
and every $\varepsilon>0$, there exists a finite-depth SympNO
$\mathcal G_{\Theta,\tau}$ with the exact GELU activation, finite width,
a finite Fourier cutoff, and $W=0$ such that
\begin{equation}
    \sup_{z\in K}
    \|\mathcal G_{\Theta,\tau}(z)-\Psi^\tau(z)\|_{\mathcal M}
    <\varepsilon.
    \label{eq:hamiltonian_flow_sympno_density}
\end{equation}
The constructed SympNO is a global $C^1$ symplectomorphism.
\end{theorem}

The approximation results complement the structural guarantees
in~\cref{sec:sympno}: SympNO can preserve symplecticity while approximating
the stated target classes arbitrarily well on compact sets.
Spatially varying coefficient fields are central to this expressivity,
as the comparison with the position-independent SNO parameterization
illustrates. This combination of structure preservation and approximation
capacity offers a possible explanation for the empirical advantages
of SympNO reported in~\cref{sec:numerical_experiments}. The proofs and auxiliary results are given in
\ref{app:gelu_density_proof}.

\textbf{Remaining gaps.} There remain two gaps between our theory and experiments: (i) \Cref{thm:hamiltonian_flow_approximation} adopts an $L^2\times L^2$ phase space, whereas the continuum PDE Hamiltonians in our experiments involve spatial derivatives and fall outside the scope of this assumption. (ii) \Cref{thm:hamiltonian_flow_approximation} assumes $W=0$ in the constructed SympNO. In practice, the trained SympNO usually has a non-zero $W$, and this does not ensure Fr\'echet $C^1$ regularity with respect to the $L^2$ topology. Bridging these gaps will be an important direction for future work.

\section{Numerical experiments}
\label{sec:numerical_experiments}
We compare SympNO with four baselines: G-SympNet~\cite{jin2020sympnets},
SNO~\cite{makara2026symplectic}, FNO~\cite{li2021fno}, and a residual
variant of FNO (ResFNO), in which a single identity skip connection
adds the input state to the final FNO output~\cite{li2021fno,he2016deep}. In this section and the experimental appendices, we write $z=(u,v)$ for the canonical state $(q,p)$ and denote the time step by $\Delta t=\tau$. Let $z_0$ denote the initial condition and $z_{\mathrm{ref}}(t)$ the corresponding reference solution.
For each model, let $\mathcal G_\Theta$ denote its learned one-step
map with time step $\Delta t$. Applying this map $n$ times gives
$z_\Theta(t)=\mathcal G_\Theta^{n}(z_0)$ at $t=n\Delta t$.

We first examine an expressivity limitation of SNO using a single
input--output pair. Consider the following wave equation with
periodic boundary conditions on \([0,1]\):
\begin{equation}
 \begin{cases}
    u_t=v,\\
    v_t=c^2u_{xx}-a(x)u
 \end{cases}
 \quad \textrm{with} \quad
 \mathcal H(u,v)=\frac12\int_0^1
 \left(v^2+c^2u_x^2+a(x)u^2\right)\,dx,
 \label{eq:variable_coefficient_wave_hamiltonian}
\end{equation}
where \(c=0.05\) and \(a(x)=0.1(1+0.3\cos(2\pi x))\).
The fixed, spatially varying coefficient breaks translation
equivariance. Starting from the constant state \(z_0=(1,0)\),
the initial acceleration \(v_t(x,0)=-a(x)\) varies in space,
and the reference state \(z_{\mathrm{ref}}\) at \(t=0.1\)
is nonconstant. We train all five models on this single pair
using \(100\) uniformly spaced periodic grid points.
For this test, FNO and ResFNO receive spatial coordinates
as additional inputs.

The position-independent SNO architecture is translation
equivariant and therefore maps constant inputs to constant
outputs. Its relative fitting error consequently satisfies
\begin{equation}
 \begin{aligned}
 \inf_{\Theta}
 \frac{\|\mathcal G_{\Theta}^{\mathrm{SNO}}(z_0)-z_{\mathrm{ref}}\|_{L^2}}
      {\|z_{\mathrm{ref}}\|_{L^2}}
 &\geq \min_{\zeta\in\mathbb R^2}
 \frac{\|\zeta-z_{\mathrm{ref}}\|_{L^2}}{\|z_{\mathrm{ref}}\|_{L^2}}
 \approx 2.1238653\times10^{-3},
 \end{aligned}
 \label{eq:constant_error_floor}
\end{equation}
where \(\zeta\) is interpreted as a spatially constant state and
\(\|\cdot\|_{L^2}\) denotes the \(L^2\) norm over both
state components. The right-hand side is the optimal constant
approximation error, which is strictly positive because the
target is nonconstant. This lower bound rules out universal
approximation by this SNO architecture on classes of Hamiltonian
flow maps containing this example.

\begin{figure}[!htbp]
 \centering
 \includegraphics[width=0.78\linewidth]{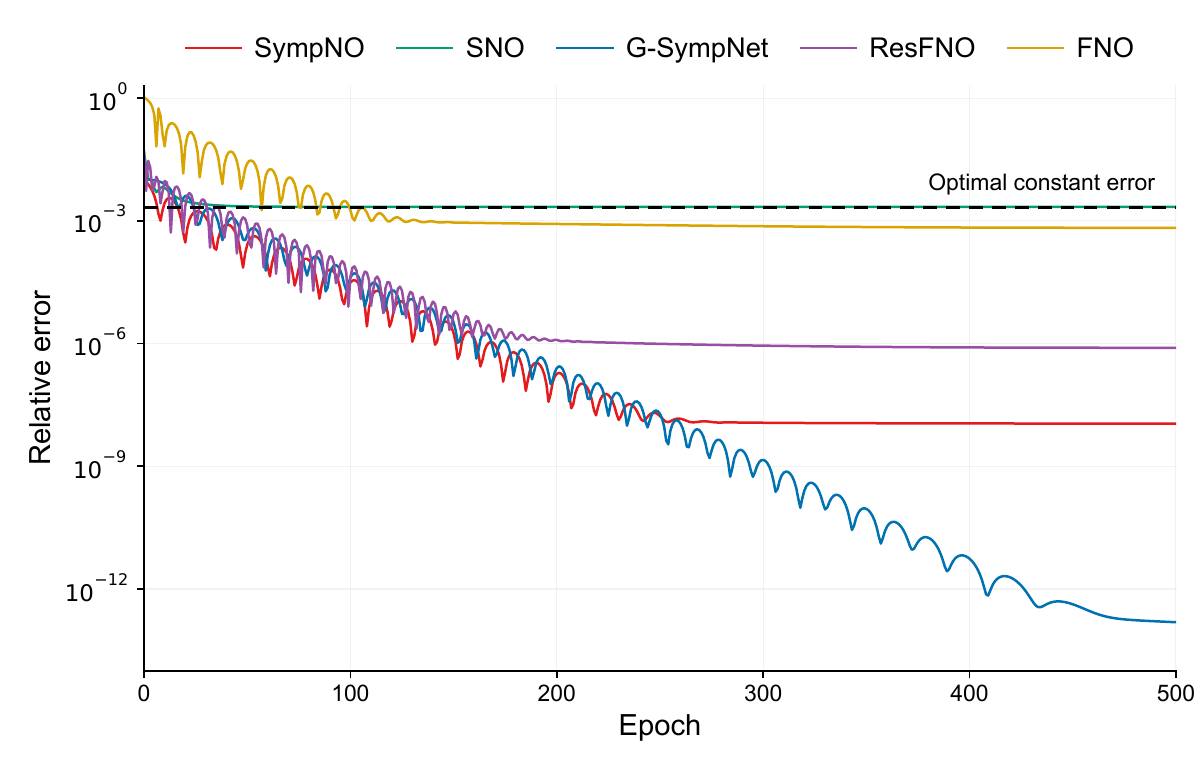}
 \caption{Relative fitting errors on a single constant-input,
 nonconstant-output pair during \(500\) Adam updates.
 The horizontal reference line denotes the optimal constant
 approximation error in \eqref{eq:constant_error_floor}.}
 \label{fig:constant_input_fit}
\end{figure}

Figure~\ref{fig:constant_input_fit} illustrates this limitation.
After \(500\) Adam updates, SNO reaches a relative fitting error
of \(2.12\times10^{-3}\), matching the optimal constant
approximation error within numerical tolerance. All four other models attain
errors below this bound, with SympNO reaching
\(1.11\times10^{-8}\). Thus, SNO nearly attains the best
constant fit, while the other models capture spatial variation
that its position-independent architecture cannot represent. \textbf{This experiment validates the previous approximation result that SNO cannot approximate the flow maps of non-translation-equivariant Hamiltonian PDEs.}

To incorporate SNO into the comparison, we next evaluate all five models
on four translation-equivariant Hamiltonian PDEs with periodic
boundary conditions on \(\Omega=[0,1]^d\):
\begin{enumerate}
    \item 
The one-dimensional linear wave equation ($c=0.05$)
\begin{equation}
 \begin{cases}
    u_t=v,\\ 
    v_t=c^2u_{xx} 
 \end{cases} \quad 
\textrm{with} \qquad 
 \mathcal H(u,v)=\frac12\int_0^1(v^2+c^2u_x^2)\,dx.
 \label{eq:wave1d_hamiltonian}
\end{equation}
\item The one-dimensional linear Schr\"odinger equation ($\alpha=0.1$)
\begin{equation}
 \mathrm{i}\psi_t=-\alpha\psi_{xx},\qquad \textrm{with} \qquad  \mathcal H(u,v)=\frac{\alpha}{2}\int_0^1(u_x^2+v_x^2)\,dx,
 \label{eq:schrodinger1d}
\end{equation}
where \(\psi=u+\mathrm{i}v\), so that \(u_t=-\alpha v_{xx}\) and \(v_t=\alpha u_{xx}\).
\item The one-dimensional nonlinear Klein--Gordon equation $(c=0.1)$
\begin{equation}
 \begin{cases}
    u_t=v,\\ 
    v_t=c^2u_{xx}-u-u^3
 \end{cases}
\quad 
\textrm{with} \qquad 
 \mathcal H(u,v)=\int_0^1
 \left(\frac12v^2+\frac{c^2}{2}u_x^2+\frac12u^2+\frac14u^4\right)\,dx.
 \label{eq:kleingordon1d_hamiltonian}
\end{equation}
\item The two-dimensional nonlinear wave equation $(c=0.05)$
\begin{equation}
 \begin{cases}
    u_t=v,\\ 
    v_t=c^2\Delta u-u^3
 \end{cases}
\quad \textrm{with} \quad
 \mathcal H(u,v)=\int_{[0,1]^2}
 \left(\frac12v^2+\frac{c^2}{2}|\nabla u|^2+\frac14u^4\right)
 \,d\boldsymbol{x}.
\end{equation}
\end{enumerate}
We observe that 
\begin{itemize}
\item \textbf{Across all four experiments, SympNO achieves the smallest one-step relative error with the fewest parameters among the compared models.}

\item \textbf{Across all four long-time prediction experiments, SympNO achieves the smallest terminal relative state error and the smallest maximum relative Hamiltonian deviation over the rollout interval.}

\item \textbf{At comparable one-step accuracy, symplectic models delay the onset of large prediction errors relative to FNO and ResFNO.}

\item \textbf{SympNO achieves an approximately 23-fold speedup in online prediction over the eighth-order symplectic integrator using 100 substeps per macro-step.}
\end{itemize}

The one-dimensional experiments use \(100\) periodic grid points and \(\Delta t=10^{-3}\); the main two-dimensional experiment uses a \(128\times128\) grid and \(\Delta t=10^{-2}\). One-step pairs are divided into training, validation, and test sets in an \(80{:}10{:}10\) ratio, identically across models. Training and evaluation use double precision. The rollout diagnostics are the relative $L^2$ state error and
the relative Hamiltonian deviation, defined by
\begin{equation}\label{eq:experiment_metrics}
 e(t)=\frac{\|z_{\Theta}(t)-z_{\mathrm{ref}}(t)\|_{L^2}}{\|z_{\mathrm{ref}}(t)\|_{L^2}},
 \qquad
 \delta_{\mathcal H}(t)=
 \frac{|\mathcal H(z_{\Theta}(t))-\mathcal H(z_0)|}{|\mathcal H(z_0)|},
\end{equation}
where \(\|\cdot\|_{L^2}\) denotes the \(L^2\) norm of the two-component state, evaluated by discrete quadrature on the spatial grid. The maximum relative Hamiltonian deviation is defined as the maximum of the relative Hamiltonian deviation over the recorded times in the rollout interval. Table~\ref{tab:models} lists the default model configurations. The experimental details are given in ~\ref{app:experimental_details}.

\begin{table}[H]
\centering\small
\def\pcdigit#1{%
  \ifx#1\relax\else
    \settowidth{\dimen0}{\normalfont\bfseries#1}%
    \makebox[\dimen0][r]{#1}%
    \expandafter\pcdigit\fi}
\newcommand{\parametercount}[2][\mdseries]
  {{\normalfont#1\pcdigit#2\relax}}
\begin{tabular}{@{}llrrrr@{}}
\toprule
Dimension & Model & Depth & Width & Modes & Parameters \\
\midrule
\textbf{1D} & \textbf{SympNO} & \textbf{4} & \textbf{256} & \textbf{32} & \parametercount[\bfseries]{102,016}\\
 & G-SympNet & 4 & 256 & --- & \parametercount{104,448}\\
 & SNO & 4 & 100 & 32 & \parametercount{5,202,772}\\
 & ResFNO & 4 & 140 & 32 & \parametercount{5,115,286}\\
 & FNO & 4 & 140 & 32 & \parametercount{5,256,862}\\
\midrule
\textbf{2D} & \textbf{SympNO} & \textbf{4} & \textbf{256} & \(\boldsymbol{(16,16)}\) & \parametercount[\bfseries]{1,086,720}\\
 & G-SympNet & 4 & 256 & --- & \parametercount{16,779,264}\\
 & SNO & 4 & 46 & \((16,16)\) & \parametercount{16,812,060}\\
 & ResFNO & 4 & 65 & \((16,16)\) & \parametercount{16,790,861}\\
 & FNO & 4 & 65 & \((16,16)\) & \parametercount{16,817,255}\\
\bottomrule
\end{tabular}
\caption{Default model configurations. Depth counts Fourier layers for FNO and ResFNO and shear modules for the symplectic models. Counts are trainable real scalars, with each complex parameter counted as two real scalars. The Modes column gives the Fourier truncation parameters, corresponding to \(|k|<32\) in one dimension and \(|k_1|,|k_2|<16\) in two dimensions.}
\label{tab:models}
\end{table}

\subsection{One-step accuracy and parameter efficiency}
\label{sec:one_step_accuracy}
For each problem, we evaluate all five models on the same \(N=100\) fresh initial conditions drawn independently from the prescribed initial-condition distribution. These initial conditions are reserved for evaluation, not for training or checkpoint selection. Each initial condition contributes one prediction over the problem's time step \(\Delta t\), with a common reference solution for all models. For the \(i\)-th initial state \(z_{0,i}\), we compute
\begin{equation}
 e_i =
 \frac{\|\mathcal G_\Theta(z_{0,i})-z_{\mathrm{ref},i}(\Delta t)\|_{L^2}}
      {\|z_{\mathrm{ref},i}(\Delta t)\|_{L^2}},
 \qquad
 \overline e = \frac{1}{N}\sum_{i=1}^{N}e_i,
 \qquad
 s_e = \left(\frac{1}{N-1}\sum_{i=1}^{N}(e_i-\overline e)^2\right)^{1/2}.
 \label{eq:one_step_statistics}
\end{equation}

\begin{table}[H]
\centering\small
\setlength{\tabcolsep}{4pt}
\resizebox{\linewidth}{!}{%
\begin{tabular}{@{}l*{4}{c}@{}}
\toprule
Model & 1D wave & Schr\"odinger & Klein--Gordon & 2D wave\\
\midrule
\textbf{SympNO} & \(\boldsymbol{(2.03\pm 0.68)\times10^{-8}}\) & \(\boldsymbol{(1.63\pm 0.91)\times10^{-6}}\) & \(\boldsymbol{(2.59\pm 1.01)\times10^{-7}}\) & \(\boldsymbol{(4.42\pm 1.31)\times10^{-6}}\)\\
SNO & \((9.60\pm 2.83)\times10^{-8}\) & \((1.06\pm 0.31)\times10^{-5}\) & \((2.33\pm 0.46)\times10^{-6}\) & \((3.56\pm 0.38)\times10^{-5}\)\\
G-SympNet & \((1.47\pm 0.65)\times10^{-6}\) & \((7.52\pm 3.12)\times10^{-5}\) & \((6.93\pm 3.31)\times10^{-6}\) & \((9.71\pm 4.69)\times10^{-4}\)\\
ResFNO & \((1.43\pm 0.68)\times10^{-6}\) & \((3.46\pm 0.99)\times10^{-6}\) & \((1.28\pm 0.34)\times10^{-6}\) & \((5.41\pm 3.25)\times10^{-6}\)\\
FNO & \((1.87\pm 0.36)\times10^{-5}\) & \((1.83\pm 0.35)\times10^{-5}\) & \((9.17\pm 2.74)\times10^{-6}\) & \((5.07\pm 1.53)\times10^{-5}\)\\
\bottomrule
\end{tabular}%
}
\caption{One-step relative state errors over \(100\) fresh initial conditions per problem, reported as mean \(\pm\) sample standard deviation \(\overline e\pm s_e\). All five models use the same initial conditions.}
\label{tab:one_step_accuracy}
\end{table}

Tables~\ref{tab:models} and~\ref{tab:one_step_accuracy} show that SympNO achieves the smallest one-step relative error with the fewest parameters among the compared models on all four problems. Its one-step relative state error has the smallest mean and sample standard deviation among all five models. Its mean errors are \(2.03\times10^{-8}\), \(1.63\times10^{-6}\), \(2.59\times10^{-7}\), and \(4.42\times10^{-6}\) for the one-dimensional wave, Schr\"odinger, Klein--Gordon, and two-dimensional wave equations, respectively.

In the two-dimensional experiment, both SympNO and G-SympNet use four modules and width \(256\), yet SympNO has only \(1{,}086{,}720\) trainable real parameters, compared with \(16{,}779{,}264\) for G-SympNet, or \(6.48\%\) as many. G-SympNet's dense weight matrices act directly on the grid degrees of freedom, so its parameter count grows with the number of grid points. SympNO instead parameterizes operators through finite Fourier modes and coefficient networks; with the module count, widths, Fourier cutoff, and coefficient-network architecture fixed, its parameter count is independent of grid size. This makes SympNO a more parameter-efficient choice for higher-dimensional problems on large grids.

\subsection{Long-time accuracy and Hamiltonian preservation}
\label{sec:longtime_accuracy}
We first evaluate all five models over multiple initial conditions at a common horizon \(T=200\), using \(N=20\) initial conditions for each one-dimensional PDE and \(N=10\) for the two-dimensional PDE. All models share the same initial conditions and reference trajectories and use the same checkpoints as in Table~\ref{tab:one_step_accuracy}. For trajectory \(i\), let \(e_i(t)\) and \(\delta_{\mathcal H,i}(t)\) denote the diagnostics in \eqref{eq:experiment_metrics}. We report
\begin{equation}
 E_{200}=\frac{1}{N}\sum_{i=1}^{N}e_i(200),
 \qquad
 D_{200}=\frac{1}{N}\sum_{i=1}^{N}
 \max_{t\in\mathcal T_{200}}\delta_{\mathcal H,i}(t),
 \qquad \mathcal T_{200}=\{0,1,\ldots,200\}.
 \label{eq:longtime_statistics_t200}
\end{equation}
Thus, \(E_{200}\) averages the terminal state errors, whereas \(D_{200}\) first takes the maximum Hamiltonian deviation along each trajectory at the recorded times and then averages these maxima. If a required diagnostic is non-finite for any initial condition, we report the number of affected initial conditions instead of a mean.

\begin{table}[H]
\centering\small
\begingroup\footnotesize
\setlength{\tabcolsep}{2.5pt}
\renewcommand{\arraystretch}{1.08}
\begin{tabular*}{\linewidth}{@{\extracolsep{\fill}}l*{8}{c}@{}}
\toprule
\multirow{2}{*}{Model} & \multicolumn{2}{c}{1D wave} & \multicolumn{2}{c}{Schr\"odinger} & \multicolumn{2}{c}{Klein--Gordon} & \multicolumn{2}{c}{2D wave}\\
\cmidrule(lr){2-3}\cmidrule(lr){4-5}\cmidrule(lr){6-7}\cmidrule(lr){8-9}
 & \(E_{200}\) & \(D_{200}\) & \(E_{200}\) & \(D_{200}\) & \(E_{200}\) & \(D_{200}\) & \(E_{200}\) & \(D_{200}\)\\
\midrule
\textbf{SympNO} & \(\mathbf{2.27{\times}10^{-3}}\) & \(\mathbf{2.92{\times}10^{-3}}\) & \(\mathbf{7.52{\times}10^{-2}}\) & \(\mathbf{1.32{\times}10^{-5}}\) & \(\mathbf{2.72{\times}10^{-2}}\) & \(\mathbf{7.02{\times}10^{-3}}\) & \(\mathbf{3.72{\times}10^{-2}}\) & \(\mathbf{1.04{\times}10^{-3}}\)\\
SNO & \(1.42{\times}10^{-2}\) & \(9.17{\times}10^{-3}\) & \(8.93{\times}10^{-1}\) & \(1.34{\times}10^{-4}\) & \(2.90{\times}10^{-1}\) & \(1.08{\times}10^{-1}\) & \(2.01{\times}10^{-1}\) & \(1.56{\times}10^{-3}\)\\
G-SympNet & \(2.22{\times}10^{-1}\) & \(1.55\) & \(2.98{\times}10^{-1}\) & \(2.69{\times}10^{-1}\) & \(5.68{\times}10^{-1}\) & \(4.34{\times}10^{-1}\) & \(2.46{\times}10^{5}\) & \(6.73{\times}10^{23}\)\\
ResFNO & \(\mathrm{NF}(8)\) & \(\mathrm{NF}(9)\) & \(\mathrm{NF}(20)\) & \(\mathrm{NF}(20)\) & \(\mathrm{NF}(20)\) & \(\mathrm{NF}(20)\) & \(3.98{\times}10^{-1}\) & \(1.27\)\\
FNO & \(\mathrm{NF}(20)\) & \(\mathrm{NF}(20)\) & \(\mathrm{NF}(12)\) & \(\mathrm{NF}(12)\) & \(6.33\) & \(2.74{\times}10^{3}\) & \(2.53\) & \(8.23{\times}10^{2}\)\\
\bottomrule
\end{tabular*}
\endgroup
\caption{Mean terminal relative state error \(E_{200}\) and mean maximum relative Hamiltonian deviation \(D_{200}\), defined in \eqref{eq:longtime_statistics_t200}. Each one-dimensional PDE uses \(N=20\) initial conditions; the two-dimensional PDE uses \(N=10\). The notation \(\mathrm{NF}(k)\) replaces a mean when \(k\) initial conditions have a non-finite required diagnostic. Boldface marks the smallest reported mean in each column.}
\label{tab:longtime_multi_initial_t200}
\end{table}

Table~\ref{tab:longtime_multi_initial_t200} shows that SympNO achieves the smallest mean terminal relative state error and mean maximum relative Hamiltonian deviation on all four PDEs. FNO or ResFNO produces non-finite diagnostics on each one-dimensional problem, while both incur substantially larger state errors than SympNO in two dimensions. G-SympNet exhibits severe error growth in the latter case, with a mean state error of \(2.46\times10^5\) and a mean maximum Hamiltonian deviation of \(6.73\times10^{23}\). SNO maintains comparatively small Hamiltonian deviations but has larger state errors than SympNO on all four PDEs. For the Schr\"odinger equation, its mean maximum Hamiltonian deviation is \(1.34\times10^{-4}\), yet its mean terminal state error reaches \(8.93\times10^{-1}\), showing that energy preservation alone does not ensure state accuracy.

\begin{figure}[!htbp]
\centering
\includegraphics[width=0.99\linewidth,height=.9\textheight,keepaspectratio]{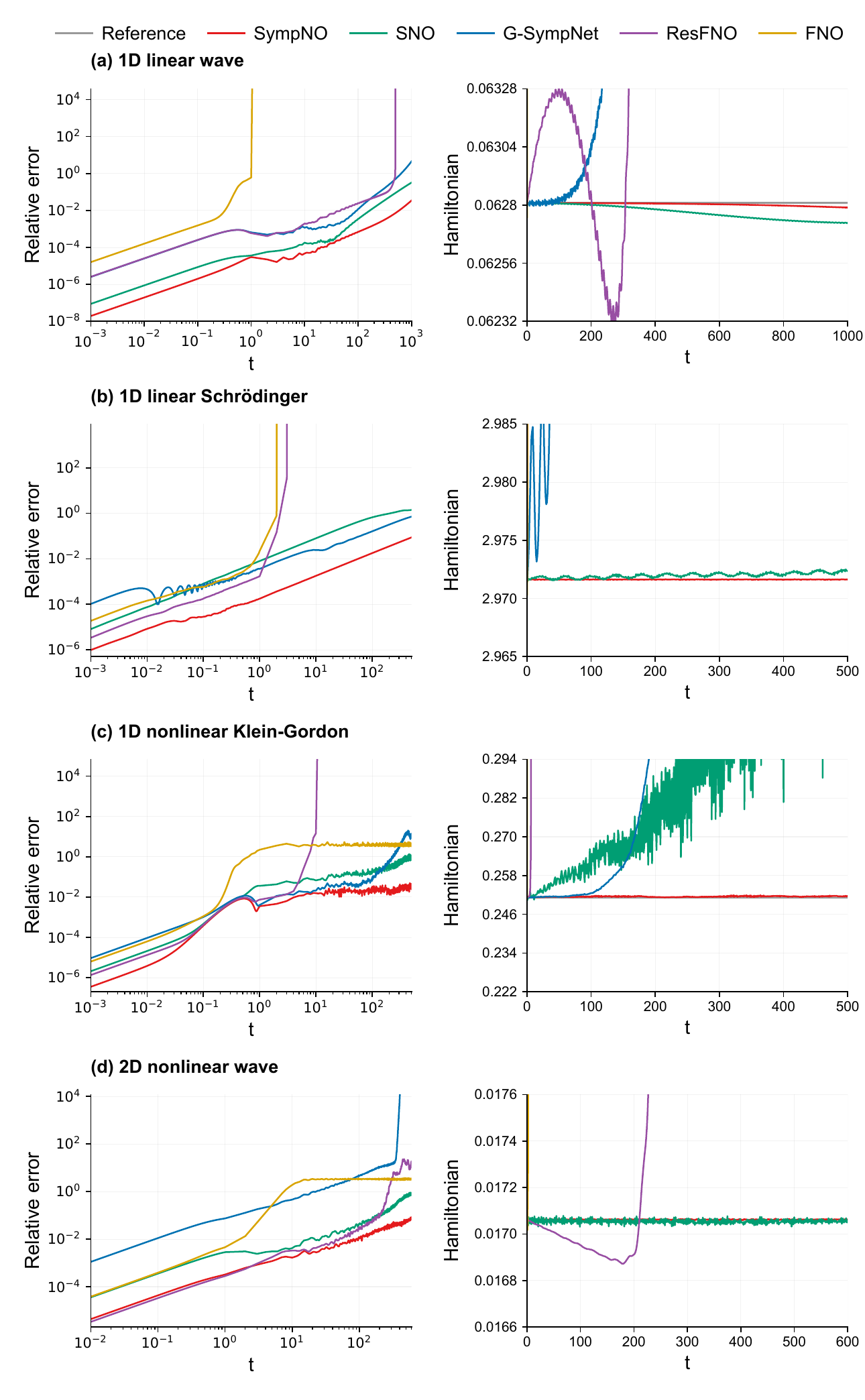}
\caption{Long-time relative state errors (left) and Hamiltonians (right) for the one-dimensional wave, Schr\"odinger, Klein--Gordon, and two-dimensional wave equations, from top to bottom. Each row shows one initial condition shared by all five models, using the same checkpoints as Tables~\ref{tab:one_step_accuracy} and~\ref{tab:longtime_multi_initial_t200}. 
}
\label{fig:error_energy}
\end{figure}

We next illustrate the temporal evolution using one initial condition per PDE, shared by all five models. Figure~\ref{fig:error_energy} shows that SympNO again achieves the smallest terminal relative state error in all four cases: \(3.46\%\) for the one-dimensional wave equation at \(T=1000\), \(8.75\%\) and \(3.33\%\) for the Schr\"odinger and Klein--Gordon equations at \(T=500\), respectively, and \(7.67\%\) for the two-dimensional wave equation at \(T=600\). The baselines accumulate larger errors; in the two-dimensional case, even the best baseline, SNO, reaches \(88.0\%\), while FNO and ResFNO reach \(335\%\) and \(1850\%\), respectively.

SympNO also achieves the smallest maximum relative Hamiltonian deviation on each displayed trajectory. Its maxima are \(3.16\times10^{-4}\), \(1.17\times10^{-5}\), \(3.09\times10^{-3}\), and \(2.37\times10^{-4}\) for the one-dimensional wave, Schr\"odinger, Klein--Gordon, and two-dimensional wave equations, respectively, over \([0,1000]\), \([0,500]\), \([0,500]\), and \([0,600]\). FNO, ResFNO, and G-SympNet exhibit much larger Hamiltonian deviations. SNO has smaller deviations than these baselines, but they remain larger than those of SympNO.

\begin{figure}[!htbp]
\centering
\includegraphics[width=\linewidth]{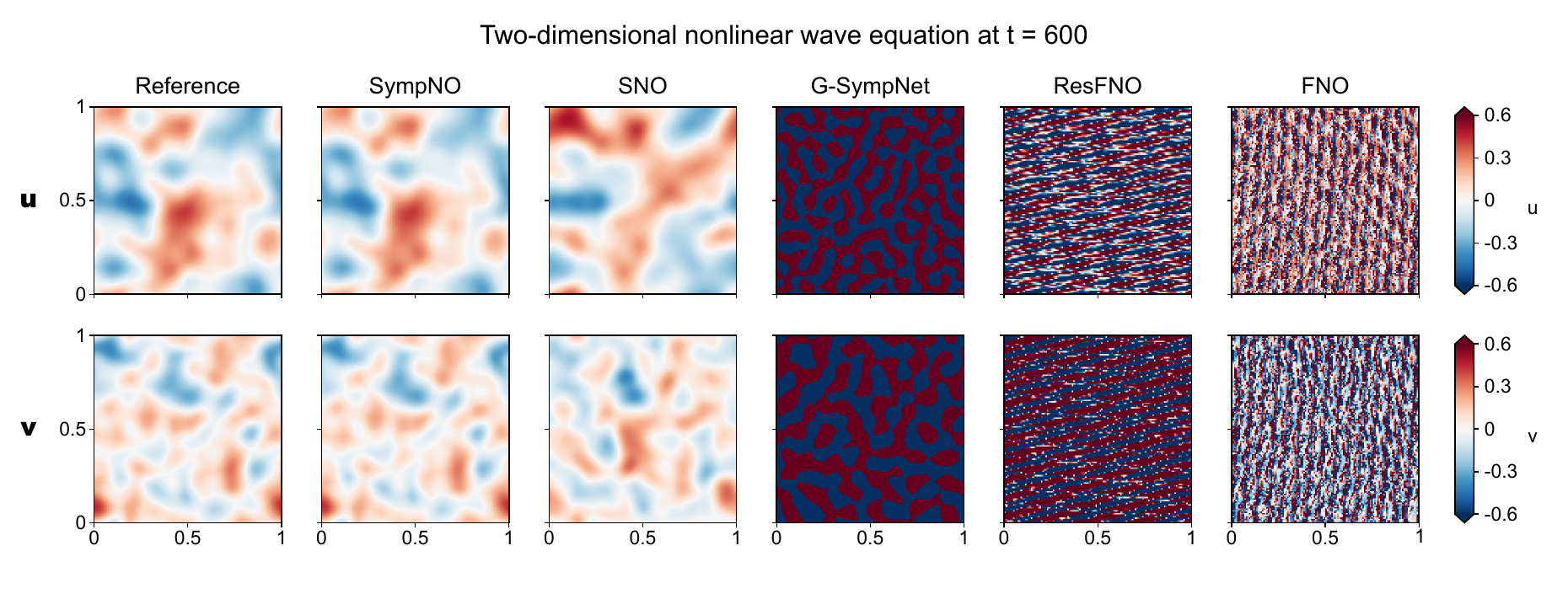}
\caption{Two-dimensional nonlinear wave equation at \(t=600\): displacement \(u\) (top) and velocity \(v\) (bottom). Columns show Reference, SympNO, SNO, G-SympNet, ResFNO, and FNO. Each row uses a shared color scale. Values outside the color limits are saturated; saturation does not imply bounded predictions.}
\label{fig:wave2d_terminal}
\end{figure}

The two-dimensional snapshots at \(T=600\) in Figure~\ref{fig:wave2d_terminal} show the corresponding differences in the predicted fields: SympNO most closely reproduces the principal displacement and velocity patterns, whereas SNO shows visible spatial deviations and the other baselines exhibit stronger distortions. Additional times and one-dimensional snapshots are given in ~\ref{app:additional_snapshots}.

\subsection{Long-time prediction at comparable one-step accuracy}
\label{sec:matched_accuracy}
\begin{figure}[!htbp]
\centering
\includegraphics[width=0.95\linewidth]{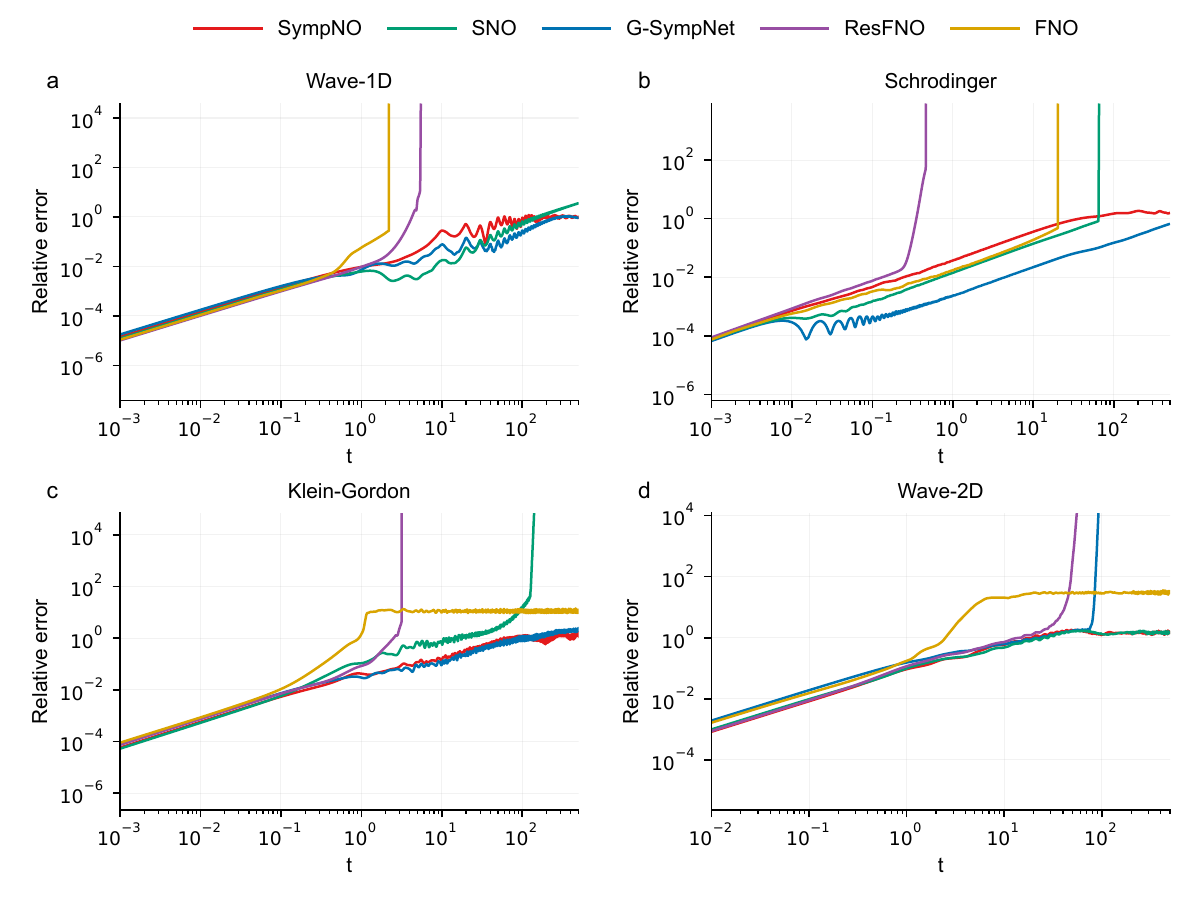}
\caption{Long-time relative state errors at comparable one-step validation MSE for (a) the one-dimensional wave equation, (b) the Schr\"odinger equation, (c) the Klein--Gordon equation, and (d) the two-dimensional wave equation. Each panel uses one initial condition shared by the five models, with \(\Delta t=10^{-3}\) in one dimension and \(\Delta t=10^{-2}\) in two dimensions, through \(T=500\). These checkpoints and configurations are distinct from the default comparison in Figure~\ref{fig:error_energy}.}
\label{fig:matched_accuracy}
\end{figure}

For all four problems in Figure~\ref{fig:matched_accuracy}, the ratio between the largest and smallest full-validation state MSE is at most \(1.15\).

Despite comparable one-step validation MSEs, the models exhibit
markedly different long-time error growth. Across all four tests,
SympNO, G-SympNet, and SNO reach a relative state error of \(1\)
later than FNO and ResFNO, or remain below this level throughout
the rollout. This delayed error growth is consistent with a
benefit from preserving symplectic structure under repeated
composition. However, the late-time deterioration of some
symplectic baselines shows that symplecticity alone does not
guarantee accurate long-time prediction.

\subsection{Inference cost relative to a fine-step symplectic reference}
\label{sec:inference_cost}
SympNO reduces online propagation time by a factor of approximately \(23\) relative to the specified eighth-order symmetric symplectic reference solver (S8) in Table~\ref{tab:inference_cost}. This separate experiment uses a two-dimensional model trained with macro-step \(\Delta t=1\), rather than the \(\Delta t=10^{-2}\) model above. The reference advances each macro-step with \(100\) substeps of size \(h=0.01\).

\begin{table}[H]
\centering\small
\begin{tabular}{@{}rrrrr@{}}
\toprule
\(T\) & S8, 100 substeps (s) & SympNO (s) & Time ratio & Relative error\\
\midrule
1 & 0.13648 & 0.00590 & 23.14\(\times\) & 0.00738\\
10 & 1.36455 & 0.05900 & 23.13\(\times\) & 0.01893\\
100 & 13.64249 & 0.58745 & 23.22\(\times\) & 0.13851\\
\bottomrule
\end{tabular}
\caption{Online propagation cost for a separately trained \(\Delta t=1\) SympNO on one fresh initial condition through \(T=100\). Time ratio is the reference runtime divided by the SympNO runtime. The last column is SympNO's accumulated relative state error against the \(100\)-substep numerical reference. Times are medians of three repetitions; training and setup costs are excluded.}
\label{tab:inference_cost}
\end{table}

At \(T=100\), the reference takes \(13.6425\) seconds and SympNO takes \(0.5874\) seconds. On this independently sampled initial condition, SympNO's relative state error against the numerical reference grows from \(0.00738\) at \(T=1\) to \(0.01893\) at \(T=10\) and \(0.13851\) at \(T=100\). The timing ratio remains nearly constant while the state error accumulates over the rollout.

Both implementations run on the same A100 GPU in double precision, with CUDA Graph execution. Times are medians of three synchronized measurements and cover online propagation, excluding training, loading, warm-up, graph capture, and input/output operations.

\section{Conclusion}
In this work, we introduced SympNO, an intrinsically symplectic neural
operator for learning the flow maps of Hamiltonian PDEs. Under the stated assumptions, we established compact-uniform approximation results for continuous variational gradients and fixed-time maps of autonomous Hamiltonian flows. Experiments on four periodic Hamiltonian PDE benchmarks showed that SympNO achieved the lowest mean one-step relative state errors with the fewest parameters among the compared models. It also attained the smallest mean terminal state errors and mean maximum relative Hamiltonian deviations in long-time tests over multiple initial conditions. Comparisons at comparable one-step accuracy further supported the benefit of symplectic structure for long-time prediction. Future work will explore structure-preserving extensions to dissipative systems and applications to more realistic physical models. Further theoretical work is needed to bridge the gap between the assumptions underlying our approximation results and the settings encountered in practice.

\section*{Acknowledgments}
The authors used GPT-5.6, with the H\'enon-map approximation results
of~\cite{turaev2003polynomial,janik2025timeadaptive} provided as context,
to assist in developing preliminary arguments for the universal approximation
properties of SympNO. The authors subsequently verified, simplified, and
organized these arguments into
\cref{lem:gelu_density,thm:gradient_operator_uat,thm:hamiltonian_flow_approximation}.
GPT-5.6 was also used to improve the language and presentation of the
manuscript and the documentation of the accompanying software library.
The authors take full responsibility for the final content. 

\appendix
\section*{Data and code availability}
Links to datasets and all code used to produce the numerical results and figures in this paper are available at
\begin{center}
    \url{https://github.com/jpzxshi/SympNO}\,.
\end{center}

\section{Preliminaries and notation}
\label{app:notation}

This appendix collects the notation and preliminary material used
throughout the proofs.
We consider the approximation properties of SympNO on the
phase space 
\begin{equation}
\mathcal M:=\mathcal X\times\mathcal X,
\qquad
\mathcal X:=L^2(\mathbb T^d;\mathbb R),
\qquad
z=(q,p),
\end{equation}
where $\mathbb T^d$ is the $d$-dimensional flat torus,
identified with $[0,1]^d$ with periodic boundary conditions.
Inner products and norms carry a subscript indicating the underlying
space. The symbol $I$ denotes the identity on the relevant space,
$J$ is the canonical skew-adjoint operator in~\eqref{eq:canonical_J},
and $\mathcal A^*$ denotes the Hilbert adjoint of a bounded linear
operator $\mathcal A$.
We use $D$ for Fr\'echet derivatives. For a differentiable functional
$\mathcal E:\mathcal X\to\mathbb R$, its Hilbert gradient is defined by
\begin{equation}
D\mathcal E(u)[h]
=
\langle\nabla\mathcal E(u),h\rangle_{\mathcal X}.
\end{equation}
When $\mathcal E\in C^2(\mathcal X;\mathbb R)$,
$\nabla^2\mathcal E(u):=D(\nabla\mathcal E)(u)$ denotes its
Riesz-represented Hessian operator. In the PDE examples,
$\delta\mathcal H/\delta u$ denotes the corresponding variational
derivative.
Let $\mathcal F$ and $\mathcal F^{-1}$ denote the Fourier transform
and its inverse.
For $N\in\mathbb N$, let
$P_N:\mathcal X\to\mathcal X$ be the real orthogonal Fourier projection
onto the finite-dimensional subspace
\begin{equation}
\begin{aligned}
\mathcal X_N
&:=
\left\{
u\in\mathcal X:
\widehat u(k)=0\ \text{if }\|k\|_\infty>N
\right\},
&
n_N&:=\dim\mathcal X_N,
\\
\Pi_N&:=P_N\oplus P_N, &
\mathcal M_N
&:=\Pi_N\mathcal M
=\mathcal X_N\times\mathcal X_N,
\end{aligned}
    \label{eq:fourier_projection_spaces}
\end{equation}
Thus $P_N$ acts on a scalar component and $\Pi_N$ on the full
phase-space state.  Orthogonality gives
$\langle P_Nu,v\rangle_{\mathcal X}
=\langle P_Nu,P_Nv\rangle_{\mathcal X}
=\langle u,P_Nv\rangle_{\mathcal X}$, and using the same projection in
both canonical components yields
\begin{equation}
    P_N^*=P_N,
    \qquad
    \Pi_N^*=\Pi_N,
    \qquad
    \Pi_NJ=J\Pi_N.
    \label{eq:projection_commutes_with_J}
\end{equation}

We use $K$ for a compact set in the
space under consideration and $\varepsilon>0$ for an approximation tolerance. The following compactness property is used in both approximation proofs.
\begin{lemma}[Fourier projections on compact sets]
\label{lem:compact_fourier_projection}
Let $(\mathcal Z,Q_N)$ denote either $(\mathcal X,P_N)$ or
$(\mathcal M,\Pi_N)$. For every compact set $K\subset\mathcal Z$,
\begin{equation}
\sup_{u\in K}\|Q_Nu-u\|_{\mathcal Z}\longrightarrow0.
\end{equation}
Moreover, the set
\begin{equation}
K^\sharp:=\overline{K\cup\bigcup_{N\geq1}Q_N K}
\end{equation}
is compact.
\end{lemma}
\begin{proof}
The projections satisfy $\|Q_N\|_{\mathrm{op}}\leq1$ and converge strongly to the
identity. Given $\eta>0$, choose a finite $\eta$-net in $ K $.
Convergence at its centers and the contraction bound give
$\sup_{u\in  K }\|Q_Nu-u\|_{\mathcal Z}<3\eta$ for all sufficiently
large $N$, proving uniform convergence.
Consequently, the sets $Q_N K $ lie arbitrarily close to $ K $ for
large $N$, while each of the finitely many remaining images is
compact. Their union with $ K $ is therefore totally bounded.
Its closure is compact because $\mathcal Z$ is complete.
\end{proof}

A functional is called cylindrical if it depends only on finitely
many Fourier modes. For an autonomous Hamiltonian $\mathcal H$ on
$\mathcal M$, set
$Y:=J\nabla\mathcal H$ and denote its flow by $\Psi^t$. The cylindrical
Fourier--Galerkin Hamiltonian and its vector field are
\begin{equation}
\mathcal H_N(z):=\mathcal H(\Pi_Nz),
\qquad
\nabla\mathcal H_N(z)
=
\Pi_N\nabla\mathcal H(\Pi_Nz),
\label{eq:cylindrical_hamiltonian}
\end{equation}
and
\begin{equation}
Y_N(z)
:=
J\nabla\mathcal H_N(z)
=
\Pi_NY(\Pi_Nz),
\label{eq:cylindrical_hamiltonian_field}
\end{equation}
respectively.  The identities follow from
$\Pi_N^*=\Pi_N$ and $\Pi_NJ=J\Pi_N$.

We write $\Psi_N^t$ for the full-space flow generated by $Y_N$. Its
restriction to the retained phase space is denoted by
\begin{equation}
\varphi_N^t:=\left.\Psi_N^t\right|_{\mathcal M_N}.
\end{equation}
Equivalently, $\varphi_N^t$ is generated on $\mathcal M_N$ by
$h_N:=\mathcal H|_{\mathcal M_N}$, whose gradient with respect to
the induced Hilbert structure is
$\nabla_{\mathcal M_N}h_N(x)=\Pi_N\nabla\mathcal H(x)$.
Here $J$ is restricted to the invariant subspace $\mathcal M_N$.
Since $Y_N$ takes values
in $\mathcal M_N$, the unresolved component remains constant, and hence
\begin{equation}
\Psi_N^t(z)
=
\varphi_N^t(\Pi_Nz)+(I-\Pi_N)z
\label{eq:cylindrical_flow_decomposition}
\end{equation}
whenever the flows are defined. 

\section{Proofs of the approximation results}
\label{app:gelu_density_proof}

\subsection{Auxiliary approximation results}
\label{app:gelu_density}

The following lemma supplies the two finite-dimensional approximation
results used in the functional-gradient proof: approximation of
gradients and approximation of spatial coefficient fields.

\begin{lemma}[Approximation properties of one-hidden-layer GELU  networks]
\label{lem:gelu_density}
Let $\sigma(s)=s\Phi_{\mathrm G}(s)$ be the exact GELU activation
\cite{hendrycks2016gaussian}, where $\Phi_{\mathrm G}$ is
the standard Gaussian distribution function.

\noindent\textup{(i)} For every $n\in\mathbb N$,
every compact $ K \subset\mathbb R^n$, every function $f$ that is $C^1$ on a
neighborhood of $ K $, and every $\varepsilon>0$, there are
$m\in\mathbb N$, $c_j,\beta_j\in\mathbb R$, and
$w_j\in\mathbb R^n$ such that
\begin{equation}
 \sup_{x\in  K }
 \left\|\nabla f(x)-\sum_{j=1}^{m}c_jw_j
       \sigma(w_j\cdot x+\beta_j)\right\|
 <\varepsilon.
 \label{eq:ridge_c1_density}
\end{equation}
\noindent\textup{(ii)} Let $\gamma:\mathbb T^d\to\mathbb R^{2ld}$ be the periodic
feature map in \eqref{eq:sympno_periodic_features}.  For every
$r\in\mathbb N$, every $h\in C(\mathbb T^d;\mathbb R^r)$, and every
$\varepsilon>0$, there is a one-hidden-layer GELU MLP of finite width,
with biases and an affine output in $\mathbb R^r$, such that
\begin{equation}
 \sup_{x\in\mathbb T^d}
 \left\|\operatorname{MLP}(\gamma(x))-h(x)\right\|_{\mathbb R^r}
 <\varepsilon.
 \label{eq:gelu_coordinate_density}
\end{equation}
\end{lemma}

\begin{proof}[Proof of \cref{lem:gelu_density}]
We use the derivative-approximation result of Hornik et
al.~\cite[Definition~3.2 and Corollary~3.4]{hornik1990universal}.
An activation $G$ is called $\nu$-finite if
\begin{equation}
G\in C^\nu(\mathbb R)
\qquad\text{and}\qquad
0<\int_{\mathbb R}|G^{(\nu)}(s)|\,ds<\infty.
\end{equation}
If $G$ is $\nu$-finite, then, for every integer
$0\leq k\leq \nu$, one-hidden-layer networks with activation $G$
can approximate every rapidly decreasing smooth function and all its
partial derivatives of order at most $k$, uniformly on compact subsets
of $\mathbb R^n$.
To obtain a gradient network, we approximate a scalar potential
together with its first derivatives. For the GELU activation $\sigma$,
define its primitive
\begin{equation}
\phi(s):=\int_0^s\sigma(\xi)\,d\xi.
\end{equation}
Writing $\rho_{\mathrm G}$ for the standard Gaussian density, direct
differentiation gives
\begin{equation}
\phi'''(s)=\sigma''(s)=(2-s^2)\rho_{\mathrm G}(s),
\qquad
0<
\int_{\mathbb R}|\sigma''(s)|\,ds
=
\int_{\mathbb R}|\phi'''(s)|\,ds
<\infty.
\label{eq:gelu_finite_derivative}
\end{equation}
Thus $\sigma$ is $2$-finite and $\phi$ is $3$-finite.

\emph{(i) Approximation of gradients.}
Let $U$ be a neighborhood of $ K $
on which $f\in C^1(U)$. Choose $\chi\in C_c^\infty(U)$ such that
$\chi=1$ near $ K $, extend $\chi f$ by zero, and mollify the resulting
function. This gives $f_\delta\in C_c^\infty(\mathbb R^n)$ such that
$f_\delta\to f$ in $C^1( K )$.
Applying~\cite[Corollary~3.4]{hornik1990universal} to $f_\delta$ with
activation $\phi$ and derivative order $k=1$ gives a potential network
\begin{equation}
f_{\mathrm{NN}}(x)=c_0+\sum_{j=1}^{m}c_j\phi(w_j\cdot x+\beta_j).
\end{equation}
Since $\phi'=\sigma$,
\begin{equation}
\nabla f_{\mathrm{NN}}(x)=\sum_{j=1}^{m}c_jw_j
\sigma(w_j\cdot x+\beta_j).
\end{equation}
The simultaneous approximation of $f_\delta$ and its first
derivatives, together with the $C^1( K )$ convergence of $f_\delta$ to
$f$, proves \eqref{eq:ridge_c1_density}.

\emph{(ii) Approximation of coefficient fields.}
The first-harmonic sine-cosine pairs in $\gamma$ separate points of
$\mathbb T^d$.
Hence, $\gamma$ is a homeomorphism onto the compact set
\begin{equation}
\Gamma:=\gamma(\mathbb T^d)\subset\mathbb R^{2ld},
\end{equation}
and $h\circ\gamma^{-1}$ is continuous on $\Gamma$. By the
Stone--Weierstrass theorem, each of its components can be approximated
uniformly on $\Gamma$ by a polynomial on $\mathbb R^{2ld}$. Multiplying
these polynomials by a smooth compactly supported cutoff that equals
one near $\Gamma$ gives a compactly supported smooth vector-valued
function. Since $\sigma$ is $2$-finite,
\cite[Corollary~3.4]{hornik1990universal}, applied componentwise with
derivative order $k=0$, gives the required finite-width GELU network.
\end{proof}

\subsection{Approximation of functional gradients}
\label{app:gradient_operator_proof}

Related finite-dimensional approximation results for gradient-structured
neural networks appear in~\cite{jin2020sympnets,chaudhari2025gradient}.
We now prove the function space result of~\cref{thm:gradient_operator_uat}.

\begin{proof}[Proof of~\cref{thm:gradient_operator_uat}]

We construct $\mathfrak g_\theta$ in four stages.  For $u$ in the compact set $ K $, the
approximation error is decomposed as
\begin{align}
\|\nabla\mathcal E(u)-\mathfrak g_\theta(u)\|_{\mathcal X}
&\leq
\|\nabla\mathcal E(u)-P_N\nabla\mathcal E(P_Nu)\|_{\mathcal X}
+\|P_N\nabla\mathcal E(P_Nu)-r_N(P_Nu)\|_{\mathcal X}
\notag\\
&\quad
+\|r_N(P_Nu)-\mathfrak g^0(u)\|_{\mathcal X}
+\|\mathfrak g^0(u)-\mathfrak g_\theta(u)\|_{\mathcal X}.
\label{eq:decomposition}
\end{align}
Here $P_N$ is the orthogonal Fourier projection, $r_N$ is the
finite-dimensional gradient approximation in
\cref{eq:finite_ridge_gradient}, represented by a finite-width,
one-hidden-layer GELU network. The corresponding ideal SympNO module
$\mathfrak g^0$, defined in \cref{eq:g0}, is constructed using localized
coefficient fields.  The four terms in \eqref{eq:decomposition}
represent, respectively, the Fourier-projection error, the
finite-dimensional network-approximation error, the localization error,
and the coefficient-network approximation error.  In the following
four steps, we bound each term uniformly on $ K $ by
$\varepsilon/4$.

\emph{Step 1: Fourier projection.}
By~\cref{lem:compact_fourier_projection}, $P_N$ converges uniformly to
the identity on $ K $, and
\begin{equation}
 K ^\sharp:=\overline{ K \cup\bigcup_{N\geq1}P_N K }
\end{equation}
is compact.
The projection error satisfies
\begin{align}
\sup_{u\in  K }
\|P_N\nabla\mathcal E(P_Nu)-\nabla\mathcal E(u)\|_{\mathcal X}
&\le
\sup_{u\in  K }
\|\nabla\mathcal E(P_Nu)-\nabla\mathcal E(u)\|_{\mathcal X} +
\sup_{u\in  K }
\|(I-P_N)\nabla\mathcal E(u)\|_{\mathcal X}.
\end{align}
The first term tends to zero because $\nabla\mathcal E$ is uniformly
continuous on $ K ^\sharp$.  The second tends to zero because
$\nabla\mathcal E( K )$ is compact and $P_N\to I$ uniformly on compact
sets.  We can fix a large 
$N$ so that this projection error is smaller than
$\varepsilon/4$.

\emph{Step 2: Finite-dimensional gradient approximation.}
Define $\mathcal E_N:=\mathcal E|_{\mathcal X_N}$. For
$v,h\in\mathcal X_N$, we have
$\nabla_{\mathcal X_N}\mathcal E_N(v)=P_N\nabla\mathcal E(v)$, because
\begin{align}
D \mathcal E_N(v)[h]
&=D\mathcal E(v)[h]
=\langle\nabla\mathcal E(v),h\rangle_{\mathcal X} =\langle P_N\nabla\mathcal E(v),h\rangle_{\mathcal X}.
\end{align}
Choose orthonormal coordinates on $\mathcal X_N$ and apply
part~(i) of~\cref{lem:gelu_density} to $\mathcal E_N$ on the compact set
$P_N K $. This gives
\begin{equation}
    r_N(v)
    =
    \sum_{j=1}^{m}c_jw_j
       \sigma(\langle w_j,v\rangle_{\mathcal X}+\beta_j),
    \qquad w_j\in\mathcal X_N,
    \label{eq:finite_ridge_gradient}
\end{equation}
with coefficients chosen so that
\begin{equation}
\begin{aligned}
\sup_{u\in  K }
\|r_N(P_Nu)-\nabla_{\mathcal X_N}\mathcal E_N(P_Nu)\|_{\mathcal X}
&=
\sup_{v\in P_N K }
\|r_N(v)-\nabla_{\mathcal X_N}\mathcal E_N(v)\|_{\mathcal X} < \frac{\varepsilon}{4}.
\end{aligned}
\end{equation}

\emph{Step 3: Realization by localized coefficient fields.}
The Fourier operator below encodes the inner product
$\langle w_j,u\rangle_{\mathcal X}$ at the spatial origin.
A coefficient field concentrated near the origin isolates the
corresponding activation value, while the adjoint approximately
reconstructs the direction $w_j$.
For $w\in\mathcal X_N$, define
\begin{equation}
\mathcal K_w:\mathcal X\to\mathcal X,
\qquad
\widehat{(\mathcal K_wu)}(k)
:=
\begin{cases}
\overline{\widehat w(k)}\,\widehat u(k),
&\|k\|_\infty\le N,\\
0,
&\|k\|_\infty>N.
\end{cases}
\end{equation}
This is the Fourier branch in \cref{eq:sympno_analysis_operator} with
$R(k)=\overline{\widehat w(k)}$, $d_g=1$, and $W=0$.
With the Fourier normalization,
evaluation at the origin gives
\begin{equation}
(\mathcal K_wu)(0)=\langle w,u\rangle_{\mathcal X}.
\end{equation}
Let $\{\rho_\delta\}_{\delta>0}$ be a nonnegative continuous
approximate identity satisfying $\int_{\mathbb T^d}\rho_\delta=1$,
with $\operatorname{supp}\rho_\delta$ contained in the
$\delta$-neighborhood of the origin.  For each $j=1,\ldots,m$, define
\begin{equation}
s_{j,u}(x):=\sigma\bigl((\mathcal K_{w_j}u)(x)+\beta_j\bigr).
\end{equation}
Define also
\begin{equation}
\omega_{j, K }(\delta)
:=\sup_{\substack{u\in  K \\x\in\operatorname{supp}\rho_\delta}}
|s_{j,u}(x)-s_{j,u}(0)|,
\qquad
M_{j, K }:=\sup_{u\in  K }|s_{j,u}(0)|.
\end{equation}
For each $j$, the corresponding error satisfies
\begin{equation}
\label{eq:third_term_single}
\begin{aligned}
&\sup_{u\in  K }
\left\|
\mathcal K_{w_j}^*\!\left[
c_j\rho_\delta\sigma(\mathcal K_{w_j}u+\beta_j)
\right]
-c_jw_j\sigma(\langle w_j,u\rangle_{\mathcal X}+\beta_j)
\right\|_{\mathcal X}\\
&=
\sup_{u\in  K }
\left\|
\mathcal K_{w_j}^*[c_j\rho_\delta s_{j,u}]
-c_jw_js_{j,u}(0)
\right\|_{\mathcal X}\\
&=
\sup_{u\in  K }
\left\|
c_j\mathcal K_{w_j}^*
[\rho_\delta(s_{j,u}-s_{j,u}(0))]
+c_js_{j,u}(0)(\mathcal K_{w_j}^*\rho_\delta-w_j)
\right\|_{\mathcal X}\\
&\le
|c_j|\left(
\|w_j\|_{\mathcal X}\,\omega_{j, K }(\delta)
+M_{j, K }\|\mathcal K_{w_j}^*\rho_\delta-w_j\|_{\mathcal X}
\right).
\end{aligned}
\end{equation}
In the last inequality, we used the Fourier definition and the estimate
$|\widehat f(k)|\le\|f\|_{L^1}$, which together imply
\begin{equation}
\|\mathcal K_{w_j}^*f\|_{\mathcal X}^2
 =\sum_{\|k\|_\infty\le N}
   |\widehat w_j(k)|^2|\widehat f(k)|^2
 \le\|w_j\|_{\mathcal X}^2\|f\|_{L^1}^2.
\end{equation}
Since \( K \) is compact and \(\mathcal K_{w_j}\) is continuous,
\(\mathcal K_{w_j}( K )\) is compact in \(\mathcal X_N\).
Because \(\mathcal X_N\) is finite dimensional and the embedding
\(\mathcal X_N\hookrightarrow C^1(\mathbb T^d)\) is continuous,
the family \(\mathcal K_{w_j}( K )\) is uniformly equicontinuous.
Since $\sigma$ is Lipschitz, the
family $\{s_{j,u}:u\in  K \}$ is also uniformly equicontinuous. Hence,
as $\operatorname{supp}\rho_\delta$ shrinks to the origin,
$\omega_{j, K }(\delta)\to0$. Moreover,
$\widehat{(\mathcal K_{w_j}^*\rho_\delta)}(k)
=\widehat w_j(k)\widehat\rho_\delta(k)
\longrightarrow\widehat w_j(k)$.
Only finitely many modes occur, and hence
$\mathcal K_{w_j}^*\rho_\delta\to w_j$ in $\mathcal X$.  Since the number $m$ of hidden units in the network is finite, we may choose $\delta>0$ so that
the error in \eqref{eq:third_term_single} is smaller than
$\varepsilon/(4m)$ for
every $j$.

Set $d_g=m$, so that
$\mathcal Y=L^2(\mathbb T^d;\mathbb R^m)$, and define
\begin{equation}
\mathcal Ku=(\mathcal K_{w_1}u,\ldots,\mathcal K_{w_m}u),
\qquad
\mathcal K^*y=\sum_{j=1}^m\mathcal K_{w_j}^*y_j,
\quad
y=(y_1,\ldots,y_m)\in\mathcal Y.
\end{equation}
Define the continuous coefficient fields
$\mathbf a^0,\mathbf b^0$ componentwise by
$a_j^0(x):=c_j\rho_\delta(x)$ and $b_j^0(x):=\beta_j$.
The corresponding ideal gradient module is
\begin{equation}
\label{eq:g0}
\mathfrak g^0(u)
:= \mathcal K^*[\mathbf a^0\odot\sigma(\mathcal Ku+\mathbf b^0)]
=\sum_{j=1}^m\mathcal K_{w_j}^*\!\left[
c_j\rho_\delta\sigma(\mathcal K_{w_j}u+\beta_j)\right].
\end{equation}
Summing the estimates in \cref{eq:third_term_single} gives
\begin{align*}
\sup_{u\in  K }
\|\mathfrak g^0(u)-r_N(P_Nu)\|_{\mathcal X}
\le
\sum_{j=1}^m\sup_{u\in  K }
\left\|
\mathcal K_{w_j}^*\!\left[
c_j\rho_\delta\sigma(\mathcal K_{w_j}u+\beta_j)\right]
-c_jw_j\sigma(\langle w_j,u\rangle_{\mathcal X}+\beta_j)
\right\|_{\mathcal X}
<\frac{\varepsilon}{4}.
\label{eq:localized_ridge_sum}
\end{align*}

\emph{Step 4: Approximation of coefficient fields.}
Choose $\mathbf b=\mathbf b^0$ exactly, using the affine output bias
of its coordinate network. By part~(ii) of~\cref{lem:gelu_density},
the other coordinate network can produce $\mathbf a$ with
\begin{equation}
\eta:=\|\mathbf a-\mathbf a^0\|_{L^\infty}
\end{equation}
arbitrarily small. Parseval's identity and the Hilbert-adjoint norm
identity give
\begin{equation}
\label{eq:C_mK}
C_{\mathcal K}
:=\|\mathcal K\|_{\mathcal X\to\mathcal Y}
=\|\mathcal K^*\|_{\mathcal Y\to\mathcal X}
\leq
\left(\sum_{j=1}^m\|w_j\|_{\mathcal X}^2\right)^{1/2}
<\infty.
\end{equation}
Since the exact GELU is globally Lipschitz and satisfies $\sigma(0)=0$,
uniformly for $u\in  K $,
\begin{align}
\|\mathfrak g_\theta(u)-\mathfrak g^0(u)\|_{\mathcal X}
&=\left\|\mathcal K^*\!\left[
(\mathbf a-\mathbf a^0)\odot\sigma(\mathcal Ku+\mathbf b^0)
\right]\right\|_{\mathcal X}\\
&\leq C_{\mathcal K}\eta\|\sigma'\|_{L^\infty}
\left(
C_{\mathcal K}\sup_{v\in  K }\|v\|_{\mathcal X}
+\|\mathbf b^0\|_{L^\infty}
\right).
\end{align}
With the localization scale fixed in Step~3, choose the coordinate
network so that this bound is smaller than $\varepsilon/4$.
Combining the four estimates in \eqref{eq:decomposition}  proves
\eqref{eq:gradient_module_uat}.

It remains to verify the structural assertion. Since $\mathcal K$
has finite Fourier range, it maps $\mathcal X$ boundedly into
$L^\infty(\mathbb T^d;\mathbb R^m)$. The chain rule on this range gives
\begin{equation}
 D\mathfrak g_\theta(u)
 =\mathcal K^*
 \operatorname{Mult}_{\mathbf a\odot\sigma'(\mathcal Ku+\mathbf b)}\mathcal K
 =D\mathfrak g_\theta(u)^*.
 \label{eq:smoothing_module_derivative}
\end{equation}
Here $\operatorname{Mult}_c$ denotes componentwise multiplication by
the real-valued vector field $c$ and is therefore self-adjoint.
The exact GELU has bounded $\sigma''$, so, for all $u,v\in\mathcal X$,
\begin{align}
\|D\mathfrak g_\theta(u)-D\mathfrak g_\theta(v)\|_{\mathrm{op}}
&\leq C_{\mathcal K}^2
\|\mathbf a\|_{L^\infty}\|\sigma''\|_{L^\infty}
\|\mathcal K(u-v)\|_{L^\infty}\\
&\leq C_{\mathcal K}^2
\|\mathbf a\|_{L^\infty}\|\sigma''\|_{L^\infty}
\|\mathcal K\|_{\mathcal X\to L^\infty(\mathbb T^d;\mathbb R^m)}
\|u-v\|_{\mathcal X}.
\end{align}
Thus the derivative is continuous in operator norm, proving the asserted
$C^1$ regularity and self-adjointness.
\end{proof}

\subsection{Approximation of Hamiltonian flow maps}
\label{app:hamiltonian_flow_proof}

Finite-dimensional precedents include the gradient-shear universality of
SympNets~\cite{jin2020sympnets}, the H\'enonNet
construction~\cite{burby2021fast}, and other exactly symplectic
map-learning architectures based on H\'enon maps or generating
functions~\cite{duruisseaux2023approximation,chen2021datadriven}.
We first approximate the Hamiltonian evolution by a finite-mode
Fourier--Galerkin system, then approximate its endpoint map by gradient
shears and lift them to the Hilbert phase space.
The resulting auxiliary proposition is used below to prove
\cref{thm:hamiltonian_flow_approximation}.

\begin{proposition}[Approximation by cylindrical gradient shears]
\label{prop:cylindrical_shear_approximation}
Under the assumptions of~\cref{thm:hamiltonian_flow_approximation},
for every compact set
$K\subset\mathcal M$ and every $\varepsilon>0$, there exist finitely many
cylindrical $C^2$
functionals $\mathcal E_1,\ldots,\mathcal E_L$ on $\mathcal X$ and
upper or lower gradient shears
$\mathcal S_1,\ldots,\mathcal S_L$ of the form
\begin{equation}
 \begin{split}
   \mathcal S_{\ell}(q,p)&=(q+\nabla\mathcal E_{\ell}(p),p),
   \quad\text{or}\\
   \mathcal S_{\ell}(q,p)&=(q,p+\nabla\mathcal E_{\ell}(q)),
 \end{split}
 \label{eq:two_gradient_shear_types}
\end{equation}
such that
\begin{equation}
    \sup_{z\in K}
    \|(\mathcal S_L\circ\cdots\circ\mathcal S_1)(z)-\Psi^1(z)\|_{\mathcal M}
    <\varepsilon.
    \label{eq:hamiltonian_flow_shear_density}
\end{equation}
Here, cylindrical means that, for each $\ell$, there exists
$N_{\ell}\in\mathbb N$ such that
$\mathcal E_{\ell}(u)
=\mathcal E_{\ell}(P_{N_{\ell}}u),
\quad u\in\mathcal X$,
where $P_{N_{\ell}}$ is the projection onto the corresponding
finite-dimensional Fourier subspace.
\end{proposition}

\begin{proof}[Proof of~\cref{prop:cylindrical_shear_approximation}]
We first project the flow onto a finite-dimensional Fourier subspace and
then apply a finite-dimensional symplectic approximation result.

\emph{Step 1: Uniform convergence of the Galerkin flow.}
We use the cylindrical Hamiltonian $\mathcal H_N$, its vector field
$Y_N$, and the associated flow $\Psi_N^t$ introduced in
\ref{app:notation}. We first estimate the difference between
the exact and projected vector fields. By the standard continuous-dependence
theorem for ODEs, the flow depends jointly continuously on time and
initial data;
hence the orbit tube
\begin{equation}
\Gamma_K
:=
\{\Psi^t(z):0\leq t\leq1,\ z\in K\}
\subset\mathcal M
\label{eq:flow_orbit_tube}
\end{equation}
is compact.
By~\cref{lem:compact_fourier_projection}, $\Pi_N$ converges uniformly
to the identity on $\Gamma_K$, and
\begin{equation}
\Gamma_K^\sharp
:=
\overline{\Gamma_K\cup\bigcup_{N\geq1}\Pi_N\Gamma_K}
\label{eq:compact_projected_flow_tube}
\end{equation}
is compact. The continuous vector field $Y$ is uniformly continuous
on $\Gamma_K^\sharp$, and its image $Y(\Gamma_K)$ is compact.
Therefore,
\begin{align}
\delta_N
&:=
\sup_{x\in\Gamma_K}
\|\Pi_NY(\Pi_Nx)-Y(x)\|_{\mathcal M}
\notag\\
&\leq
\sup_{x\in\Gamma_K}
\|Y(\Pi_Nx)-Y(x)\|_{\mathcal M}
+
\sup_{x\in\Gamma_K}
\|(I-\Pi_N)Y(x)\|_{\mathcal M}
\longrightarrow0.
\label{eq:flow_cylindrical_consistency}
\end{align}
The first term tends to zero by uniform continuity on
$\Gamma_K^\sharp$, while the second tends to zero because the
projections converge uniformly on the compact set $Y(\Gamma_K)$.

We next estimate the difference between the projected and exact flows.
On their common interval of existence, define
\begin{equation}
e_N(t)
:=
\sup_{z\in K}
\|\Psi_N^t(z)-\Psi^t(z)\|_{\mathcal M}.
\end{equation}
For every $z_0\in K$, write $z_N(t):=\Psi_N^t(z_0)$ and
$z(t):=\Psi^t(z_0)$.  The corresponding integral equations give
\begin{align}
\label{eq:u_N-u}
z_N(t)-z(t)
&=\int_0^t
\left[
\Pi_NY\bigl(\Pi_N z_N(s)\bigr)-Y\bigl(z(s)\bigr)
\right]\,ds\\
&=\int_0^t
\Pi_N\left[
Y\bigl(\Pi_N z_N(s)\bigr)-Y\bigl(\Pi_N z(s)\bigr)
\right]\,ds +
\int_0^t
\left[
\Pi_NY\bigl(\Pi_N z(s)\bigr)-Y\bigl(z(s)\bigr)
\right]\,ds. \notag
\end{align}
By the continuity of $DY$ and the compactness of $\Gamma_K$, there
exist $r_K>0$ and $L_K<\infty$ such that
\begin{equation}
\|DY(y)\|_{\mathrm{op}}\leq L_K,
\qquad
y\in U_{2r_K}(\Gamma_K),
\end{equation}
where $U_{2r_K}(\Gamma_K)
:=
\left\{y\in\mathcal M:
\operatorname{dist}_{\mathcal M}(y,\Gamma_K)<2r_K\right\}$ is the open $2r_K$-neighborhood of $\Gamma_K$.
Indeed, continuity makes $DY$ locally bounded near each point of
$\Gamma_K$, and a finite subcover gives a common radius and bound.
For all sufficiently large $N$,
\begin{equation}
\label{eq:x_in_Gamma_K}
\sup_{x\in\Gamma_K}
\|(I-\Pi_N)x\|_{\mathcal M}
<
\frac{r_K}{2}.
\end{equation}
Fix such an $N$, and consider the maximal interval $[0,T)$, with
$T\leq1$, on which all projected solutions issuing from $K$ exist and
$e_N(s)<r_K/2$. Uniform local existence for initial data in the compact set
$\Pi_NK$, together with $e_N(0)=0$ and the continuity of $e_N$,
ensures that $T>0$. For $0\leq s<T$ and $0\leq\lambda\leq1$, a point
on the line segment joining $\Pi_N\Psi^s(z_0)$ and
$\Pi_N\Psi_N^s(z_0)$ satisfies
\begin{align*}
&\left\|\Pi_N\Psi^s(z_0)
+\lambda\bigl(\Pi_N\Psi_N^s(z_0)-\Pi_N\Psi^s(z_0)\bigr)
-\Psi^s(z_0)\right\|_{\mathcal M}
\leq
\|(I-\Pi_N)\Psi^s(z_0)\|_{\mathcal M}
+\lambda e_N(s)
<r_K.
\end{align*}
Thus this segment lies in $U_{2r_K}(\Gamma_K)$, and the mean-value
formula gives
\begin{equation}
\left\|
Y\bigl(\Pi_N\Psi_N^s(z_0)\bigr)
-
Y\bigl(\Pi_N\Psi^s(z_0)\bigr)
\right\|_{\mathcal M}
\leq
L_Ke_N(s).
\end{equation}
Taking norms in~\eqref{eq:u_N-u} therefore yields,
for $0\leq t<T$,
\begin{equation}
e_N(t)
\leq
\int_0^t
\bigl(L_Ke_N(s)+\delta_N\bigr)\,ds.
\label{eq:flow_galerkin_gronwall}
\end{equation}
Gronwall's inequality gives
\begin{equation}
e_N(t)\leq c_K\delta_N,
\qquad
c_K:=
\begin{cases}
(e^{L_K}-1)/L_K, & L_K>0,\\
1, & L_K=0.
\end{cases}
\end{equation}
For all sufficiently large $N$, we have $c_K\delta_N<r_K/2$.
This strict bound rules out a first exit through $e_N=r_K/2$.
Moreover, the low-mode trajectories remain in a bounded subset of the
finite-dimensional space $\mathcal M_N$, so the ODE continuation
theorem rules out loss of existence at or before time one. Consequently,
the projected solutions extend through time one, the bound holds on
$[0,1]$, and
\begin{equation}
\sup_{\substack{0\leq t\leq1\\ z\in K}}
\|\Psi_N^t(z)-\Psi^t(z)\|_{\mathcal M}
=
\sup_{0\leq t\leq1}e_N(t)
\leq
c_K\delta_N
\longrightarrow0.
\label{eq:flow_galerkin_convergence}
\end{equation}

\emph{Step 2: Finite-dimensional symplectic approximation.}
Fix $N$ sufficiently large that the Galerkin error
in~\eqref{eq:flow_galerkin_convergence} is smaller than $\varepsilon/2$.
We apply Turaev's polynomial approximation
theorem~\cite[Theorem~2]{turaev2003polynomial}, with the proof correction
in~\cite[Section~3]{janik2025timeadaptive}, to the finite-dimensional
endpoint map. Since Step~1 establishes its existence only for initial
states in $\Pi_NK$, we first use a Hamiltonian cutoff to obtain a
globally defined symplectic map that preserves these trajectories.

Choose a real orthonormal basis of $\mathcal X_N$ and use the same
basis for the $q$- and $p$-components.  This identifies
$\mathcal M_N$ with the standard symplectic space
$\mathbb R^{2n_N}$.  Recall from \ref{app:notation} that
$\varphi_N^t$ is the finite-dimensional Hamiltonian evolution generated by
$h_N=\mathcal H|_{\mathcal M_N}$. Its existence through time one
for initial data in $\Pi_NK$ was established in Step~1.  The
decomposition \eqref{eq:cylindrical_flow_decomposition} gives
\begin{equation}
\Psi_N^1(z)
=
\varphi_N^1(\Pi_Nz)+(I-\Pi_N)z.
\label{eq:cylindrical_time_one_map}
\end{equation}
The corresponding finite-dimensional orbit set
\begin{equation}
\Gamma_{K,N}
:=
\left\{
\varphi_N^t(x):
x\in\Pi_NK,\ 0\leq t\leq1
\right\},
\end{equation}
is compact, since it is the continuous image of the compact set
$[0,1]\times\Pi_NK$.

We next introduce a compactly supported Hamiltonian cutoff. This produces a globally defined
symplectic endpoint map without altering the trajectories in $\Gamma_{K,N}$. Choose a bounded open set
$U_N\subset\mathcal M_N$ containing $\Gamma_{K,N}$ and a function
$\chi_N\in C_c^\infty(\mathcal M_N)$ such that $\chi_N=1$ on $U_N$.
Define
\begin{equation}
\widehat h_N(x)
:=
\chi_N(x)h_N(x),
\qquad x\in\mathcal M_N.
\label{eq:finite_dimensional_hamiltonian_cutoff}
\end{equation}
Then $\widehat h_N\in C_c^3(\mathcal M_N)$, and its Hamiltonian vector
field $J\nabla\widehat h_N$ is $C^2$ and compactly supported. It
therefore generates a global $C^2$ flow $\widehat\varphi_N^t$ whose
inverse is the negative-time flow. By
\cref{prop:hamiltonian_flow}, this flow is symplectic.
On $U_N$, we have $\chi_N=1$ and $\nabla\chi_N=0$, and therefore
\begin{equation}
\nabla\widehat h_N
=
\nabla h_N.
\end{equation}
Every trajectory issuing from $\Pi_NK$ remains in
$\Gamma_{K,N}\subset U_N$.
Uniqueness of solutions therefore implies
\begin{equation}
\widehat\varphi_N^t(x)=\varphi_N^t(x),
\qquad
x\in\Pi_NK,\quad 0\leq t\leq1.
\end{equation}
In particular, $\widehat\varphi_N^1:\mathcal M_N\to\mathcal M_N$ is a
global $C^2$ symplectic diffeomorphism that agrees with
$\varphi_N^1$ on $\Pi_NK$.

Let $B_N\subset\mathcal M_N$ be an open Euclidean
ball containing $\Pi_NK$.  We apply the $r=1$ case of Turaev's
theorem~\cite[Theorem~2]{turaev2003polynomial} to
$\widehat\varphi_N^1|_{B_N}:B_N\to\mathcal M_N$.
The theorem provides an integer $M\in\mathbb N$ and polynomial
functions $V_j:\mathbb R^{n_N}\to\mathbb R$, $j=1,\ldots,4M$, such
that the composition of H\'enon-like maps
\begin{equation}
R_N:=f_{4M}\circ\cdots\circ f_1,
\qquad
f_j(q,p):=\bigl(p,-q+\nabla V_j(p)\bigr),
\label{eq:henon_composition}
\end{equation}
approximates $\widehat\varphi_N^1$ in the $C^1$ topology on
compact subsets of $B_N$. We use only the resulting $C^0$ estimate
\begin{equation}
\sup_{x\in\Pi_NK}
\left\|
R_N(x)-\widehat\varphi_N^1(x)
\right\|_{\mathcal M_N}
<
\frac{\varepsilon}{2}.
\label{eq:turaev_flow_endpoint}
\end{equation}

\emph{Step 3: Gradient-shear factorization and lifting.}
To connect the H\'enon composition $R_N$ to the architecture, consider
one factor $f_j$ on $\mathbb R^{2n_N}$. Define
\begin{equation}
 \begin{aligned}
S_+^q(q,p)&:=(q+p,p)
=\left(q+\nabla_p\left(\frac12\|p\|_{\mathbb R^{n_N}}^2\right),p\right),\\
S_-^p(q,p)&:=(q,p-q)
=\left(q,p+\nabla_q\left(-\frac12\|q\|_{\mathbb R^{n_N}}^2\right)\right),\\
S_{V_j}^p(q,p)&:=(q,p+\nabla V_j(q)).
 \end{aligned}
\end{equation}
Then
$S_+^q\circ S_-^p\circ S_+^q(q,p)=(p,-q)$, and hence
\begin{equation}
    f_j
    =S_{V_j}^p\circ S_+^q\circ S_-^p\circ S_+^q.
    \label{eq:henon_shear_factorization}
\end{equation}
Thus every H\'enon factor is exactly a composition of alternating upper
and lower gradient shears, so the full composition has the form used in
\eqref{eq:sympno_composition}.

Using the chosen basis to identify $\mathcal X_N$ with
$\mathbb R^{n_N}$, extend each finite-dimensional potential $V_j$ to
$\mathcal X$ by
\begin{equation}
\widetilde{\mathcal V}_j(u):=V_j(P_Nu),
\qquad
\nabla\widetilde{\mathcal V}_j(u)=P_N\nabla V_j(P_Nu).
\end{equation}
Each associated shear leaves the unresolved Fourier modes unchanged.
Equivalently, the resulting full-space shear
composition is the identity lift
\begin{equation}
    \widetilde R_N(z)
    :=R_N(\Pi_Nz)+(I-\Pi_N)z.
    \label{eq:turaev_identity_lift}
\end{equation}
Relabel the constituent lifted shears as
$\mathcal S_1,\ldots,\mathcal S_L$.  Their generating functionals are
cylindrical and $C^2$, and
\begin{equation}
\widetilde R_N
=\mathcal S_L\circ\cdots\circ\mathcal S_1.
\end{equation}
The lifted $S_+^q$ and $S_-^p$ are generated by
$\frac12\|P_Nu\|_{\mathcal X}^2$ and
$-\frac12\|P_Nu\|_{\mathcal X}^2$, respectively. Combining
\cref{eq:turaev_flow_endpoint} with
\cref{eq:turaev_identity_lift,eq:cylindrical_time_one_map} therefore
gives
\begin{equation}
 \sup_{z\in K}
 \|\widetilde R_N(z)-\Psi_N^1(z)\|_{\mathcal M}
 =\sup_{x\in\Pi_NK}
 \|R_N(x)-\widehat\varphi_N^1(x)\|_{\mathcal M_N}
 <\varepsilon/2.
 \label{eq:lifted_turaev_error}
\end{equation}
Combining this estimate with
\eqref{eq:flow_galerkin_convergence} proves
\eqref{eq:hamiltonian_flow_shear_density}.
\end{proof}

\begin{proof}[Proof of~\cref{thm:hamiltonian_flow_approximation}]
It suffices to prove the result for $\tau=1$.
For any fixed $\tau>0$, the Hamiltonian $\tau\mathcal H$ generates the
flow $z\mapsto\Psi^{\tau t}(z)$, whose time-one map is $\Psi^\tau$.
Moreover, a unit-scale SympNO can be written in the form
$\mathcal G_{\Theta,\tau}$ by dividing each coefficient field
$\mathbf a$ by $\tau$ in~\eqref{eq:sympno_gradient_operator}.
We therefore write $\mathcal G_\Theta:=\mathcal G_{\Theta,1}$ below.

Apply~\cref{prop:cylindrical_shear_approximation} with tolerance
$\varepsilon/2$, using the alternating shear composition constructed
in its proof.
This gives a finite composition of cylindrical
gradient shears
$\mathcal S_L\circ\cdots\circ\mathcal S_1$ satisfying
\begin{equation}
\sup_{z\in K}
\left\|
(\mathcal S_L\circ\cdots\circ\mathcal S_1)(z)-\Psi^1(z)
\right\|_{\mathcal M}
<\frac{\varepsilon}{2}.
\end{equation}
We now replace the exact shears by SympNO layers and control the
accumulated error. Set $F_0=I$ and
$F_{\ell}=\mathcal S_{\ell}\circ\cdots\circ\mathcal S_1$.
The sets $F_{\ell}(K)$ are compact. Choose $R>0$ so that they all lie in
the open ball $B_R(0)\subset\mathcal M$, for $0\leq \ell\leq L$.
Each exact shear is generated by a cylindrical $C^2$ functional, so
its derivative is bounded on $B_{R+1}(0)$: the relevant Fourier
coefficients range over a bounded set with compact closure in a
finite-dimensional space. Thus all $\mathcal S_{\ell}$ are Lipschitz
on this ball with a common constant $\Lambda\geq1$.
Choose $\eta>0$ such that
\begin{equation}
\eta\sum_{j=0}^{L-1}\Lambda^j<\min\{1,\varepsilon/2\}.
\end{equation}

Construct the layers successively, starting from $G_0=I$.
Given $G_{\ell-1}$, apply~\cref{thm:gradient_operator_uat} to the
appropriate component of the compact set $G_{\ell-1}(K)$:
the $p$-component for a $q$-update, or the $q$-component for a
$p$-update. This gives a SympNO layer $\mathcal B_{\ell} :=\mathcal B_{\theta_\ell,1}$ with $W=0$
such that
\begin{equation}
\sup_{x\in G_{\ell-1}(K)}
\|\mathcal B_{\ell}(x)-\mathcal S_{\ell}(x)\|_{\mathcal M}<\eta.
\end{equation}
Set $G_{\ell}=\mathcal B_{\ell}\circ G_{\ell-1}$ and
\begin{equation}
e_{\ell}:=\sup_{z\in K}\|G_{\ell}(z)-F_{\ell}(z)\|_{\mathcal M},
\qquad e_0=0.
\end{equation}
If $e_{\ell-1}<1$, then $G_{\ell-1}(K)\subset B_{R+1}(0)$.
The layer approximation bound and the Lipschitz bound for
$\mathcal S_{\ell}$ therefore give
\begin{equation}
e_{\ell}\leq\eta+\Lambda e_{\ell-1}.
\end{equation}
Induction yields
\begin{equation}
e_{\ell}\leq\eta\sum_{j=0}^{\ell-1}\Lambda^j
<\min\{1,\varepsilon/2\},
\qquad 1\leq \ell\leq L.
\end{equation}
In particular, $\mathcal G_\Theta:=G_L$ satisfies
\begin{equation}
\sup_{z\in K}
\left\|
\mathcal G_\Theta(z)
-
(\mathcal S_L\circ\cdots\circ\mathcal S_1)(z)
\right\|_{\mathcal M}
<\frac{\varepsilon}{2}.
\end{equation}
The triangle inequality then gives
\begin{align}
\sup_{z\in K}
\|\mathcal G_\Theta(z)-\Psi^1(z)\|_{\mathcal M}
&\leq
\sup_{z\in K}
\left\|\mathcal G_\Theta(z)
-(\mathcal S_L\circ\cdots\circ\mathcal S_1)(z)\right\|_{\mathcal M}
\\
&\quad+
\sup_{z\in K}
\left\|(\mathcal S_L\circ\cdots\circ\mathcal S_1)(z)
-\Psi^1(z)\right\|_{\mathcal M}
<\varepsilon.
\end{align}

Each approximating gradient module is $C^1$ and has a self-adjoint
derivative by~\cref{thm:gradient_operator_uat}.  Consequently, each
layer $\mathcal B_{\ell}$ has a $C^1$ inverse obtained by subtracting the
same update from the component changed by the forward map. Moreover,
its block derivative satisfies
\begin{equation}
D\mathcal B_{\ell}(z)^*
J
D\mathcal B_{\ell}(z)
=J.
\end{equation}
Hence every layer is a global $C^1$
symplectomorphism, and so is their finite composition by~\cref{prop:symplectic_composition}.
\end{proof}

\section{Experimental details}
\label{app:experimental_details}

\textbf{Data and reference solutions.}
Each one-dimensional dataset contains \(100{,}000\) independent initial states on \(100\) uniformly spaced periodic grid points, each contributing one pair separated by \(\Delta t=10^{-3}\).
The two components are independent random Fourier series with modes \(0,\ldots,12\), Gaussian coefficients weighted by \(\exp[-(k/6)^4]\), and maximum absolute grid amplitudes sampled independently from \([0.25,1]\). In the Schr\"odinger problem, the two components are the real and imaginary parts of \(\psi\), respectively.

For the two-dimensional problem, \(200\) trajectories are sampled on a \(128\times128\) grid with \(\Delta t=10^{-2}\). The initial components are independent Gaussian random fields containing integer wavevectors \(|\boldsymbol{k}|\leq8\), including zero, weighted by \(\exp[-(|\boldsymbol{k}|/4)^4]\). Each component is rescaled to a maximum absolute amplitude drawn uniformly from \([0.25,1]\). We retain \(50\) adjacent-state pairs per trajectory, beginning at \(n=0,20,\ldots,980\), giving \(10{,}000\) pairs.
All datasets use the same \(80{:}10{:}10\) pair-level split with seed \(42\) for the five models.

The linear-wave and Schr\"odinger reference trajectories use their analytical Fourier flows. Long-time references for the nonlinear problems use an eighth-order symmetric symplectic splitting that combines the exact Fourier linear flow with the nonlinear potential substep, using step size \(\Delta t/4\).

\textbf{Training and architectures.}
In the current training configuration, all models use Adam for \(500\) epochs, a batch size of \(8\), shuffled training samples, and double precision. The training loss is the state MSE:
\begin{equation}
 \mathcal L_{\mathrm{state}}(\Theta)=\operatorname{MSE}(\mathcal G_{\Theta}(z_0),z_1).
\end{equation}

Table~\ref{tab:models} gives the default architectures. Each SNO module contains a four-layer linear operator with adjoint-paired weights. ResFNO uses projection width \(128\). SympNO's coefficient networks have widths \(4\!\to\!16\!\to\!256\) in one dimension and \(8\!\to\!32\!\to\!256\) in two dimensions. All nonlinear activations are GELU.

\textbf{Model selection.}
The fresh-initial-condition one-step comparison selects the smallest validation state MSE from each completed \(500\)-epoch training run, before evaluating the new initial conditions.

\section{Additional snapshots}
\label{app:additional_snapshots}
\begin{figure}[!htbp]
\centering
\includegraphics[width=\linewidth,height=.82\textheight,keepaspectratio]{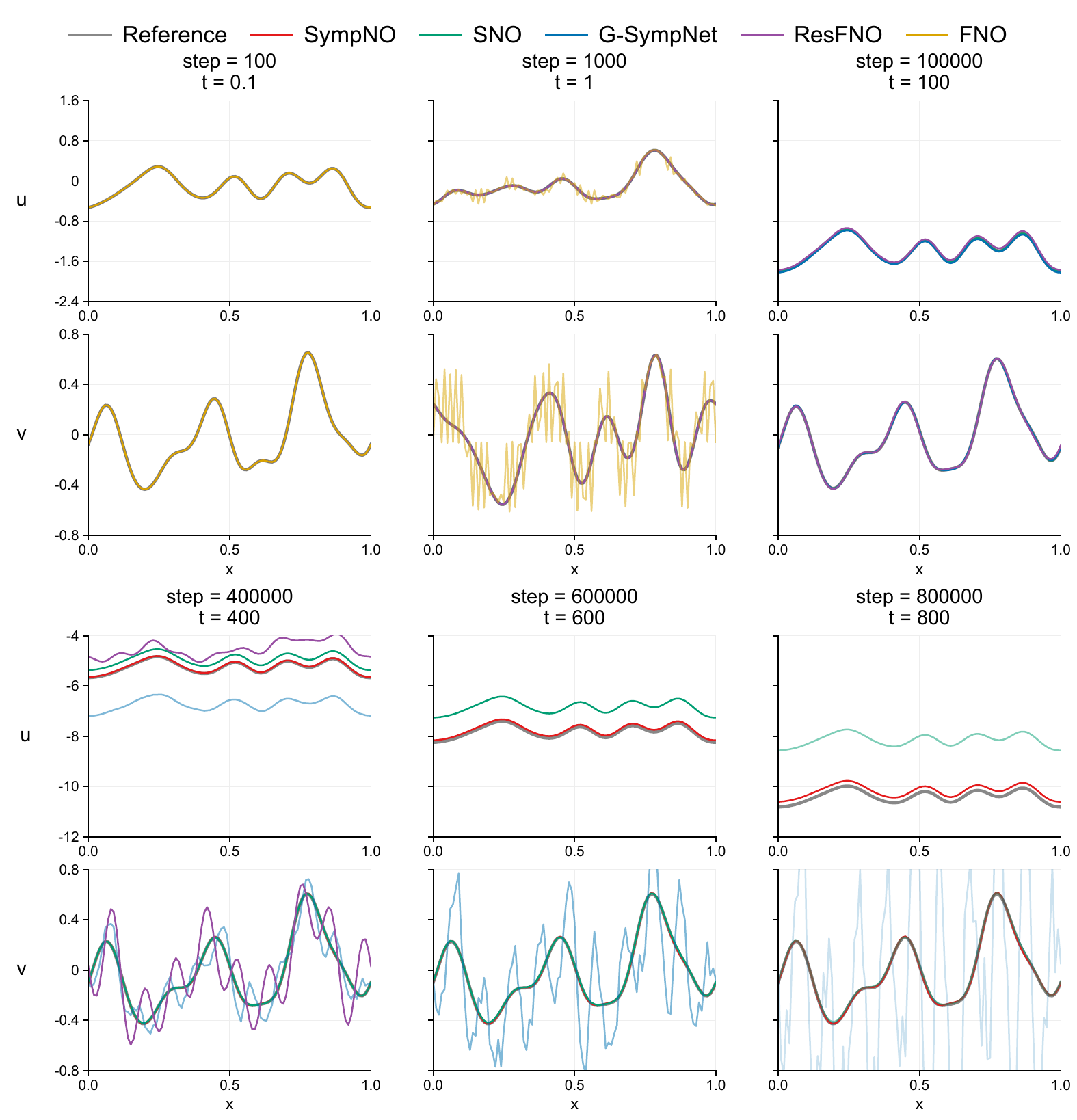}
\caption{One-dimensional wave snapshots at \(t=0.1,1,100,400,600,800\); each group shows \(u\) above \(v\). FNO at \(t=1\) and ResFNO at \(t=400\) show deviations, with relative errors of \(60.2\%\) and \(14.6\%\), respectively. At \(t=800\), SympNO remains close to the reference (\(2.01\%\)), compared with \(204\%\) for G-SympNet and \(21.6\%\) for SNO. Curves with larger errors have lower opacity; predictions following a non-finite output are omitted.}
\label{fig:wave1d_snapshots}
\end{figure}

\begin{figure}[p]
\centering
\includegraphics[width=\linewidth,height=.82\textheight,keepaspectratio]{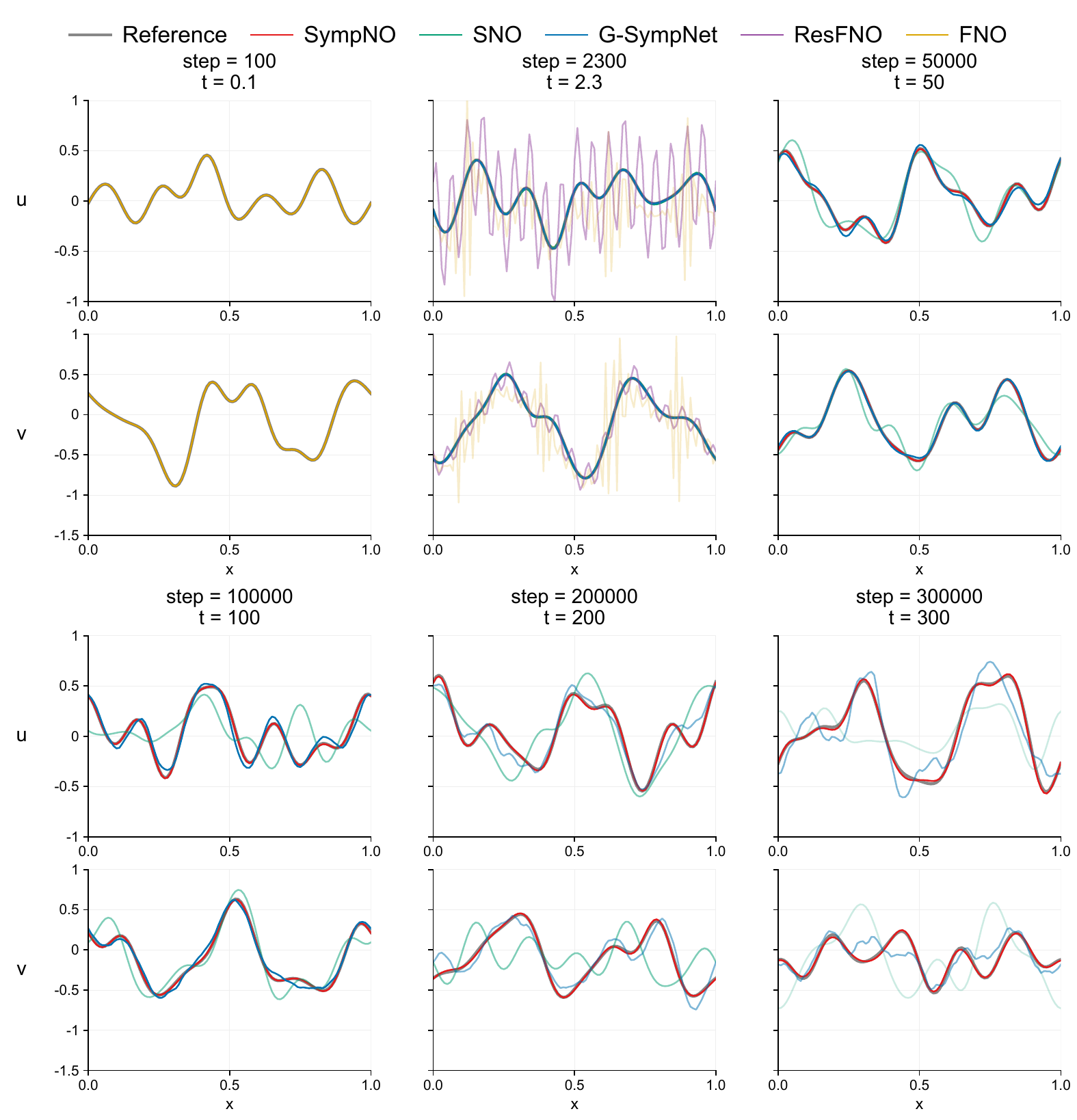}
\caption{Schr\"odinger snapshots at \(t=0.1,2.3,50,100,200,300\); each group shows \(u=\Re\psi\) above \(v=\Im\psi\). ResFNO and FNO at \(t=2.3\) exhibit spurious oscillations, with relative errors of \(97.5\%\) and \(114\%\), respectively. At \(t=300\), SympNO follows the reference more closely (\(5.29\%\)) than G-SympNet (\(46.7\%\)) and SNO (\(123\%\)). Curves with larger errors have lower opacity; predictions following a non-finite output are omitted.}
\label{fig:schrodinger1d_snapshots}
\end{figure}

\begin{figure}[p]
\centering
\includegraphics[width=\linewidth,height=.82\textheight,keepaspectratio]{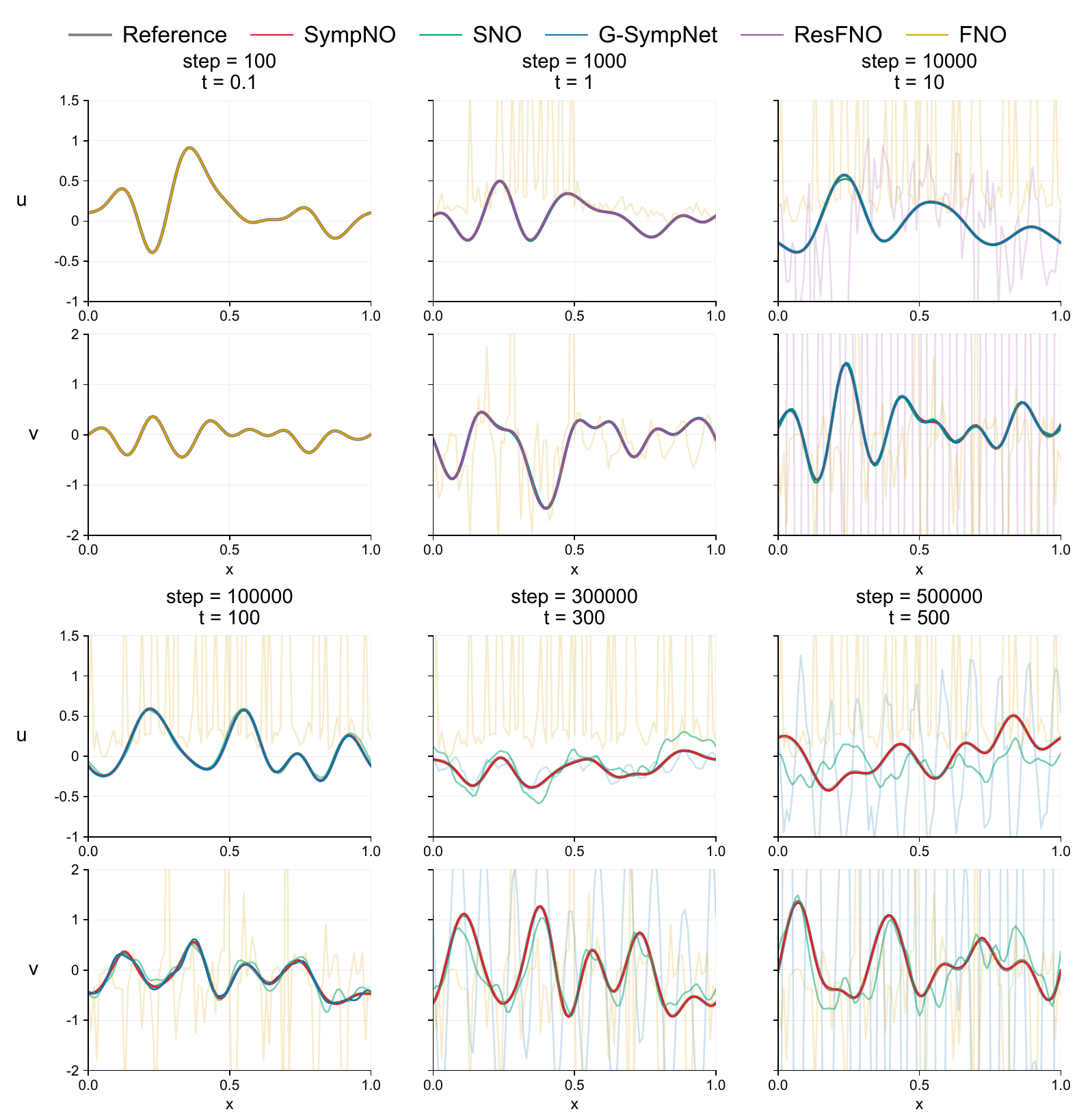}
\caption{Klein--Gordon snapshots at \(t=0.1,1,10,100,300,500\); each group shows \(u\) above \(v\). FNO already deviates markedly at \(t=1\), with a relative error of \(224\%\); ResFNO develops large oscillations at \(t=10\). At \(t=500\), SympNO remains close to the reference (\(3.33\%\)), whereas SNO reaches \(77.0\%\) and G-SympNet exhibits strong oscillations (\(1.15\times10^{3}\%\)). Curves with larger errors have lower opacity; ResFNO predictions following a non-finite output are omitted.}
\label{fig:kleingordon1d_snapshots}
\end{figure}

\begin{figure}[p]
\centering
\includegraphics[width=\linewidth,height=.82\textheight,keepaspectratio]{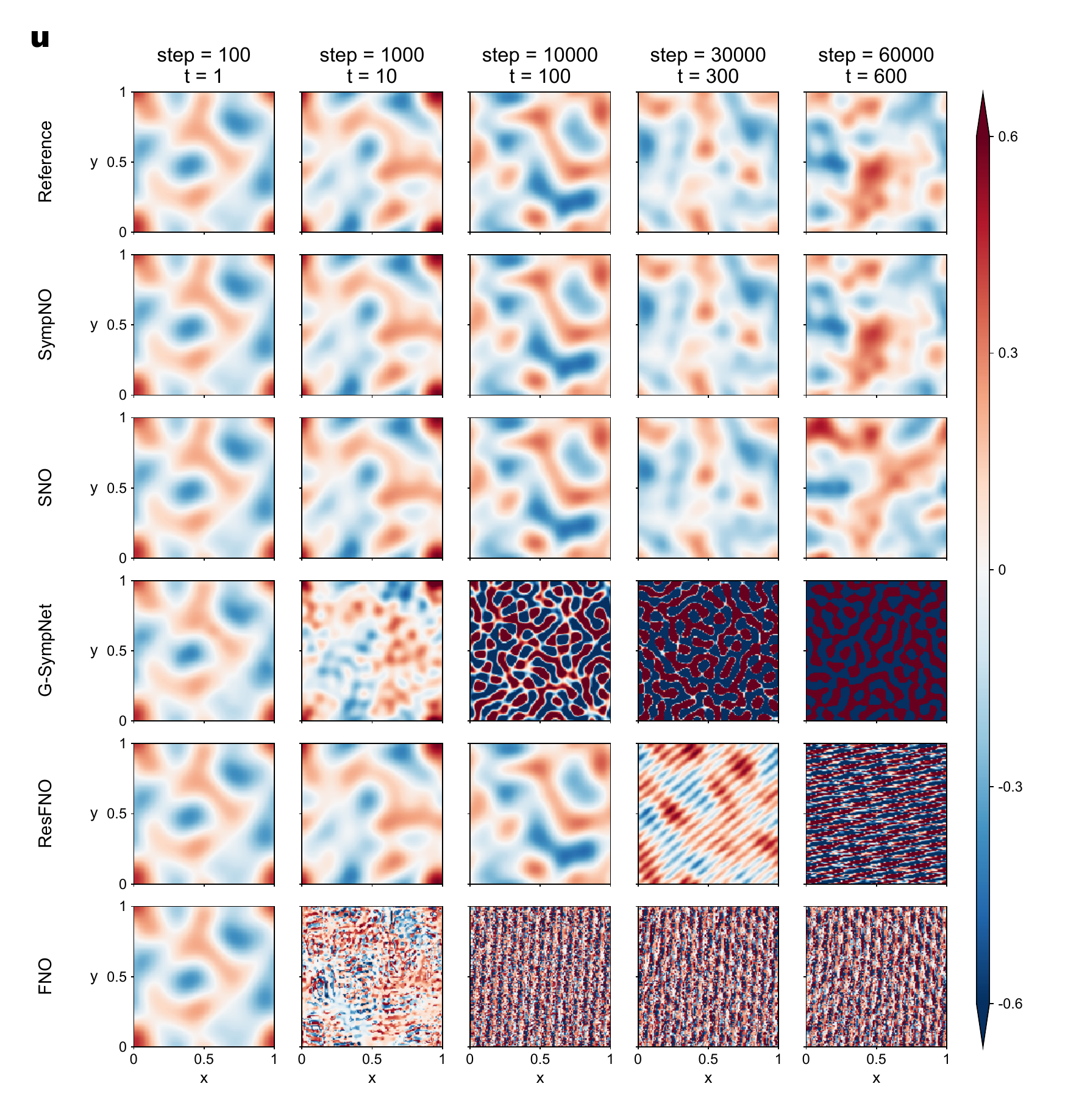}
\caption{Two-dimensional displacement \(u\) at \(t=1,10,100,300,600\). Rows show Reference, SympNO, SNO, G-SympNet, ResFNO, and FNO. FNO is visibly distorted at \(t=10\) (\(189\%\) relative error). At \(t=600\), SympNO preserves the main spatial pattern (\(7.67\%\)), while SNO, ResFNO, and G-SympNet reach \(88.0\%\), \(1.85\times10^{3}\%\), and \(4.59\times10^{17}\%\), respectively. The common color scale is \([-0.6,0.6]\); values outside these limits are saturated.}
\label{fig:wave2d_snapshots}
\end{figure}

\begin{figure}[p]
\centering
\includegraphics[width=\linewidth,height=.82\textheight,keepaspectratio]{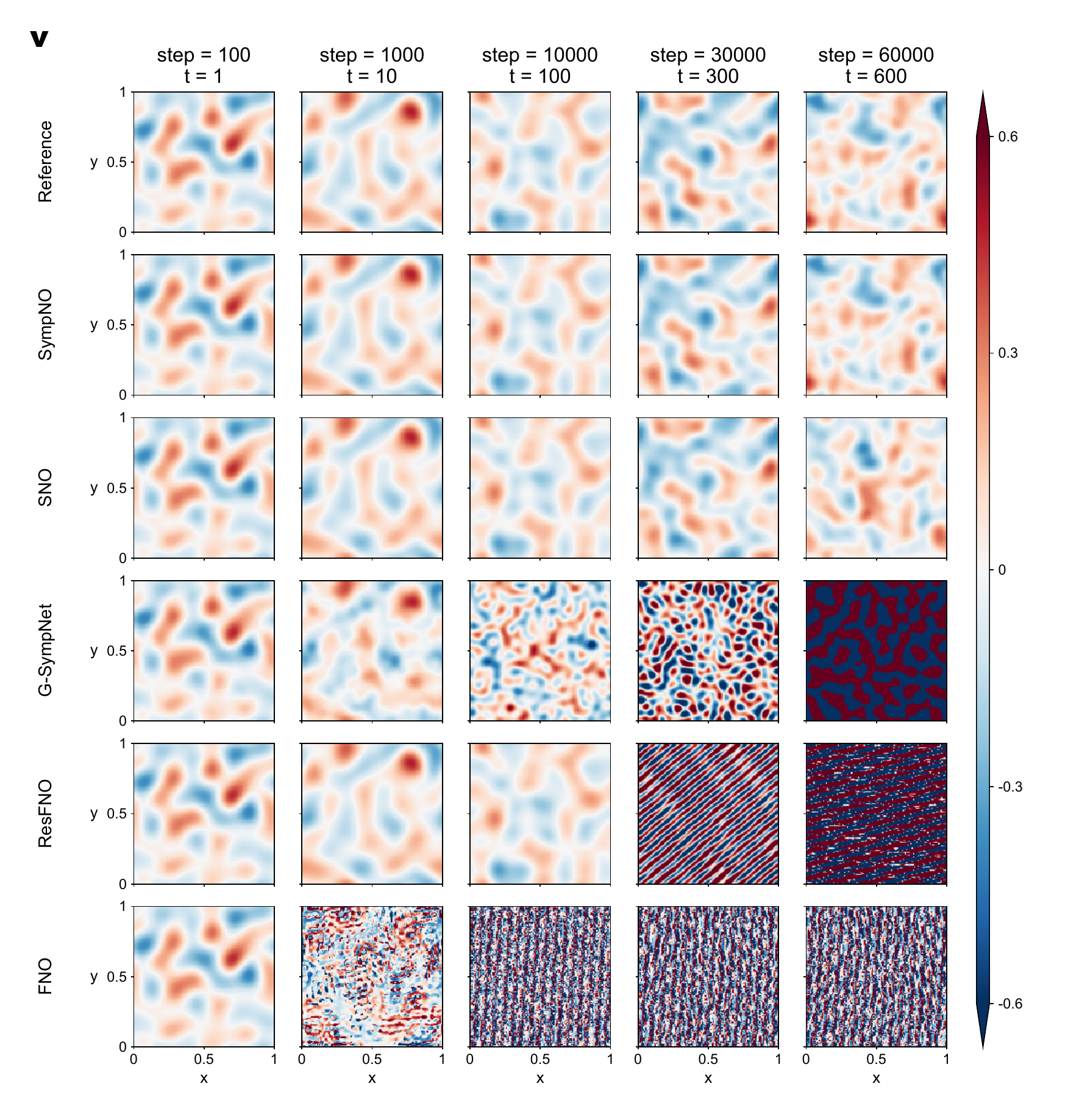}
\caption{Two-dimensional velocity \(v\) for the same times and trajectory as Figure~\ref{fig:wave2d_snapshots}; rows and color-scale conventions are unchanged. At \(t=100\), G-SympNet shows pronounced oscillations, with a relative state error of \(457\%\), whereas ResFNO, SympNO, and SNO retain the reference pattern (\(2.94\%\), \(1.13\%\), and \(4.22\%\), respectively). ResFNO develops pronounced oscillations by \(t=300\). At \(t=600\), SNO also shows visible spatial deviations, while SympNO remains closer to the reference.}
\label{fig:wave2d_snapshots_v}
\end{figure}

The following figures show snapshots from the same test trajectories as the main long-time comparison in Figure~\ref{fig:error_energy}. Figures~\ref{fig:wave1d_snapshots}, \ref{fig:schrodinger1d_snapshots} and~\ref{fig:kleingordon1d_snapshots} present the one-dimensional wave, Schr\"odinger, and Klein--Gordon results, respectively. Each figure compares the predicted and reference profiles of both state components at selected early and late times. Figures~\ref{fig:wave2d_snapshots} and~\ref{fig:wave2d_snapshots_v} show the displacement \(u\) and velocity \(v\) for the two-dimensional wave equation, respectively. Their final columns at \(t=600\) correspond to the terminal comparison in Figure~\ref{fig:wave2d_terminal}. These snapshots complement the error and Hamiltonian curves by showing how spatial differences develop during the rollout. All relative errors quoted in the captions are measured in the \(L^2\) norm for the joint state \(z=(u,v)\).


\bibliographystyle{elsarticle-num}
\bibliography{references}
\end{document}